\documentclass[letterpaper]{article} % DO NOT CHANGE THIS
\usepackage[ccby]{aaai2027}  % DO NOT CHANGE THIS
\usepackage[hyphens]{url}  % DO NOT CHANGE THIS
\usepackage{graphicx} % DO NOT CHANGE THIS
\usepackage{natbib}  % DO NOT CHANGE THIS AND DO NOT ADD ANY OPTIONS TO IT
\usepackage{caption} % DO NOT CHANGE THIS AND DO NOT ADD ANY OPTIONS TO IT
\usepackage{algorithm}
\usepackage{algorithmic}
\usepackage{bm}
\usepackage{amsmath}
\usepackage{multirow}
\usepackage{threeparttable}
\usepackage{subcaption}  % preamble 中
\usepackage{makecell}
\usepackage{amssymb}
\usepackage{newfloat}
\usepackage{listings}
\DeclareCaptionStyle{ruled}{labelfont=normalfont,labelsep=colon,strut=off} % DO NOT CHANGE THIS
\floatstyle{ruled}
\newfloat{listing}{tb}{lst}{}
\floatname{listing}{Listing}

\usepackage{booktabs}

\title{No Expert Left Behind: Calibrating MoE Quantization \\ from the Router Itself}
\author{
    Houji Wen\textsuperscript{\rm 1,2}\equalcontrib\thanks{This work was conducted during his internship at Houmo AI.},
    Jiangyong Yu\textsuperscript{\rm 2}\equalcontrib,
    Yuan Cheng\textsuperscript{\rm 3}\equalcontrib, 
    Zukang Xu\textsuperscript{\rm 2},
    Zhixuan Chen\textsuperscript{\rm 2}, Xing Hu\textsuperscript{\rm 2}, \\
    Jian Yang\textsuperscript{\rm 1,3}, Jun Li\textsuperscript{\rm 1,3}\corresponding, Dawei Yang\textsuperscript{\rm 2}\corresponding
}
\affiliations{
    \textsuperscript{\rm 1}School of Computer Science and Engineering, Nanjing University of Science and Technology, China \\
    \textsuperscript{\rm 2}Houmo AI, China ~~
    \textsuperscript{\rm 3}School of Intelligence Science and Technology, Nanjing University, China \\
    dawei.yang@houmo.ai  ~~
    junli@njust.edu.cn
}

\begin{document} % 从这里开始

\maketitle
\begin{abstract}
Mixture-of-Experts (MoE) architectures are central to scaling large language models, and post-training quantization (PTQ) is essential for their deployment. 
Methods such as GPTQ rely on calibration data to estimate per-expert Hessians, but in MoE this calibration faces two problems specific to its routing mechanism. 
(1) \textbf{Expert starvation}: the Router distributes tokens unevenly, leaving many experts with too few calibration samples for a reliable Hessian. (2) \textbf{Corpus-biased calibration}: a single corpus covers only part of each expert's activation directions, leaving the model fragile under distribution shift.
We propose \textbf{FEED}, a calibration algorithm that generates synthetic tokens directly from Router weights, addressing both problems without any external corpus. 
The key idea is that the difference vector $w_i - w_j$ between two Router weights is the normal of their decision boundary, giving a data-agnostic direction that the Router assigns to expert $i$. An RMSNorm correction then matches these vectors to the scale of real hidden states, turning them into drop-in calibration tokens.
Experiments across Mixtral, GPT-OSS, Qwen2, and Qwen3 MoE models show that FEED consistently outperforms GPTQ and MoEQuant under W3 quantization, with the largest gains under out-of-distribution (C4) evaluation.
\end{abstract}

\begin{links}
    \link{Code}{https://github.com/njustwhj/FEED-MoE}
\end{links}

\section{Introduction} % AAAI
Mixture-of-Experts (MoE)~\cite{shazeer2017outrageously, jacobs1991adaptive} architectures have become the dominant paradigm for scaling large language models (LLMs)~\cite{DeepSeek-V3, qwen3, Mixtral, gpt-oss}. By activating only a subset of experts per token through a learned Router, MoE models achieve far larger parameter counts while keeping inference compute comparable to dense models. However, this scaling advantage comes at the cost of increased memory. All experts must remain stored during inference, which leads to massive model footprints and makes MoE deployment increasingly memory-bound. 

% Post-training quantization (PTQ) offers a practical solution. It compresses model weights into low-bit representations without retraining, and has become one of the most effective approaches for deploying MoE LLMs on resource-constrained hardware.
% But this same design makes deployment hard: every expert must reside in memory, pushing total footprints into the hundreds of billions and making MoE inference memory-bound. Post-training quantization (PTQ) compresses weights to low precision without retraining, and has become the most practical route to deploying MoE LLMs on real-world hardware.

\begin{figure}[t]
  \includegraphics[width=\columnwidth]{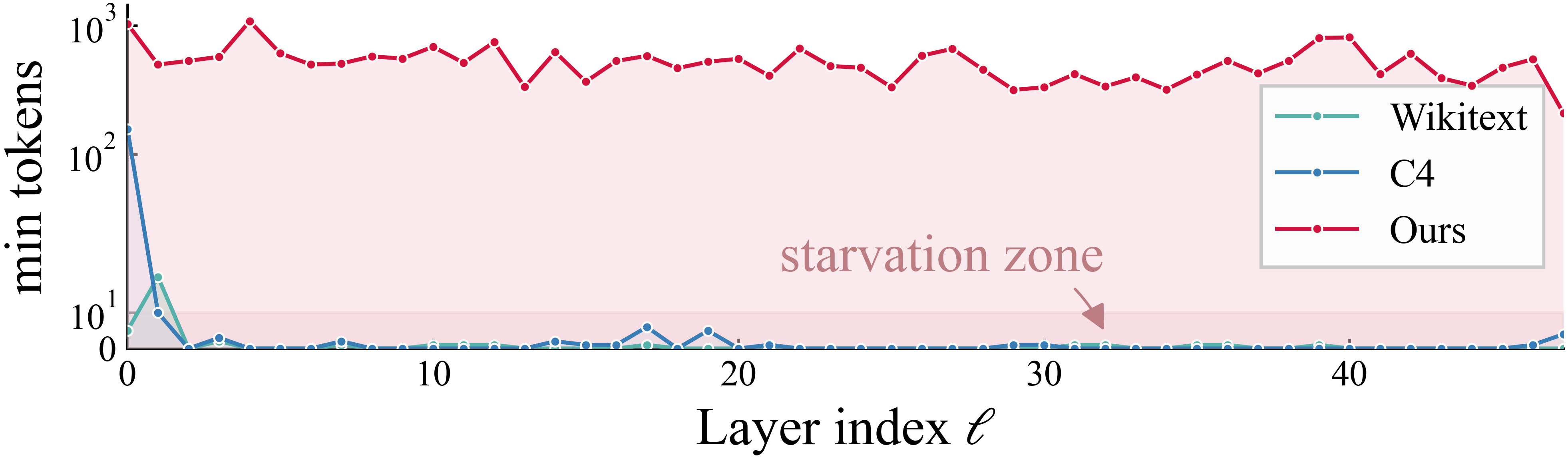}
  \includegraphics[width=\columnwidth]{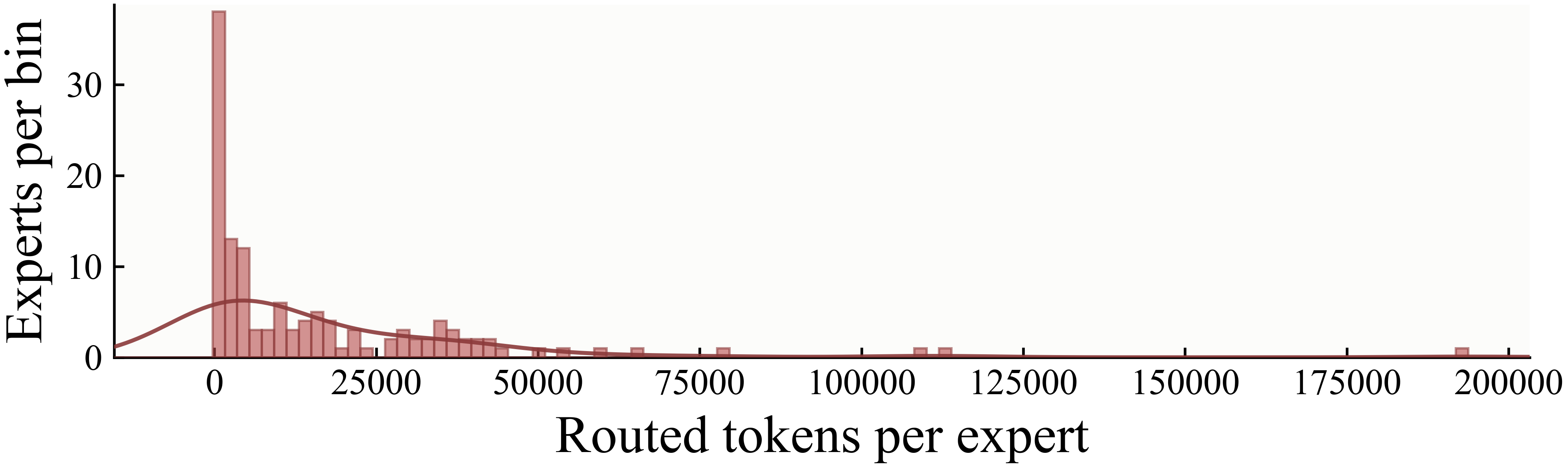}
  \caption{Expert starvation under Wiki. \textbf{Top}: Per-layer minimum tokens-per-expert on Qwen3-30B-A3B (128×2048 samples, log scale). Both Wikitext and C4 leave the least-allocated expert with near-zero tokens in most layers; FEED raises this floor by 2–3 orders of magnitude. \textbf{Bottom}: Token count per expert at layer 12 shows a heavy long-tailed distribution, with many experts near zero.}
  \label{fig:fig_01}
\end{figure}

% PTQ commonly applies to two types of tensors: weights and activations. Quantizing activations for LLMs is particularly  difficult, as outliers in the activation distribution cause severe accuracy degradation under low precision. Weight-only quantization is therefore a more practical option. This choice also aligns with the nature of MoE inference, since autoregressive decoding is bounded by memory bandwidth rather than compute, reducing the weight footprint alone already relieves the dominant bottleneck. 

Post-training quantization (PTQ) offers a practical solution. It compresses model weights into low-bit representations without retraining, and has become one of the most effective approaches for deploying MoE LLMs on resource-constrained hardware. Among different PTQ settings, weight-only quantization is particularly suitable for MoE inference, as autoregressive decoding is primarily constrained by memory bandwidth rather than computation. Reducing the weight footprint therefore directly alleviates the dominant deployment bottleneck.

% Building on this, we focus on weight-only PTQ, where GPTQ ~\cite{frantar2022gptq} has become the de facto methods for dense LLMs. Both rely on a small calibration set to estimate how quantization error should be distributed across weights. Their effectiveness therefore hinges on how well the calibration data represents the layer's true input distribution.
Under this weight-only PTQ setting, we focus on GPTQ ~\cite{frantar2022gptq}, which has become a widely adopted approach for quantizing dense LLMs. GPTQ relies on a small calibration set to estimate how quantization errors should be compensated across weights. Its effectiveness therefore hinges on how well the calibration data represents the true input distribution of each layer.

However, this assumption breaks down in the MoE setting. The Router dispatches each token to only a small subset of experts, and this routing is inherently imbalanced: some experts receive far more tokens than others. Recent MoE-specific PTQ methods are largely built around this observation. 
\textbf{EAQuant} ~\cite{fu2025eaquant} supplements calibration with additional samples drawn from the Wiki training corpus to ensure that each expert receives sufficient data. 
\textbf{MoEQuant} ~\cite{hu2025moequant} further introduces an expert-balance constraint into beam search, steering self-generated calibration data toward an even distribution across experts.
Together, these methods reflect a shared recognition that data-driven calibration is the central bottleneck of MoE quantization.

While these methods ease token imbalance, they cannot control where the Router actually sends tokens, and only alleviate rather than resolve the underlying problem. As the expert pool grows, mild imbalance escalates into two problems that calibration data alone cannot solve.
(1). \textbf{Expert starvation}. In large expert pools, more data raises the total token count but cannot ensure every expert is adequately covered, since token distribution is decided by the Router alone. Consider Qwen3-30B-A3B: each batch of 128×2048 tokens passes through a Router that selects Top-8 out of 128 experts, so each expert should receive 2048×8 tokens on average. In practice, nearly every layer contains experts that receive close to zero tokens (Figure~\ref{fig:fig_01}), leaving their Hessians fundamentally under-determined.
% (2). \textbf{Calibration overfitting}. A second, orthogonal problem stems from the calibration corpus rather than routing. Existing methods estimate each expert's Hessian from a single corpus such as WikiText-2, so the Hessian inevitably encodes that corpus's idiosyncrasies. The quantized model then degrades under distributional shift, such as on out-of-distribution C4 inputs.
(2). \textbf{Corpus-biased calibration} 
A second limitation comes from estimating each expert’s Hessian using tokens from a single calibration corpus, such as WikiText-2. These tokens may cover only a limited subset of the expert’s activation directions, causing the Hessian to reflect corpus-specific statistics while missing rarely observed, routing-sensitive directions. This can reduce robustness under distribution shift, e.g., on C4. 
% Existing methods attack both problems by changing the calibration data. 
Thus, there is a need for a calibration signal that is free of corpus bias and can be routed to any target expert on demand.

We propose \textbf{F}eeding \textbf{E}xpert-starved layers via \textbf{E}xpert \textbf{D}ifferencing (\textbf{FEED}), a Router-guided calibration method for MoE quantization. Our key insight is that the Router weights $\textbf{W}$ themselves encode expert decision boundaries.
Building on this, we observe that the difference vector $w_i - w_j$ is exactly the normal of the boundary between experts $i$ and $j$. This normal points into expert $i$'s region, so it supplements expert $i$'s calibration set. An RMSNorm correction then aligns its scale with real hidden states, and the Router itself verifies that the resulting token still reaches expert $i$. FEED thus augments each expert's calibration set with corpus-independent signals.

% , so calibration tokens can be built directly from the Router. 
% The difference vector $w_i - w_j$ between two experts is the normal of their decision boundary, and is routed to expert $i$.  
% An RMSNorm correction then aligns its scale with real hidden states, and the Router itself verifies that the resulting token still reaches expert $i$. 
% FEED thus feeds starved experts directly and supplies corpus-independent boundary directions.

% which turns the Router's own weights into calibration tokens. Our key insight is that these weights already encode where each expert lives. For two experts i and j, the difference vector $w_i - w_j$ is the normal of the decision boundary between them, so a token built along this direction is routed to expert i. An RMSNorm correction then matches this vector to the scale of real hidden states, turning it into a drop-in calibration token. FEED directly feeds starved experts, and because its signal comes from the model's own weights rather than any corpus, it also mitigates corpus-biased calibration — with no external data, no training, and no gradients.

Our contributions are summarized as follows:

\begin{itemize}

    \item We identify and quantify two structural problems in MoE quantization. Expert starvation leaves many experts with near-zero calibration tokens in most layers, which additional data alone cannot reliably fix, while corpus-biased calibration confines each expert's Hessian to a single corpus and leaves the model fragile under distribution shift.
  
    \item We propose FEED, a plug-and-play augmentation for MoE quantization that constructs calibration tokens from Router weight differences $w_i - w_j$ alone. We show these differences are the decision-boundary normals between experts and are routed to the target expert.
    
    % \item Building on these advancements, FEED demonstrates robust performance across four MoE models under aggressive W3 and W4 quantization. As a plug-and-play augmentation to GPTQ and MoEQuant, it improves the zero-shot average by up to +6.3 points and recovers Mixtral's perplexity from 6.28 to 4.95, with its largest gains under out-of-distribution C4 evaluation.
    \item As a plug-and-play augmentation to GPTQ and MoEQuant, FEED achieves consistent W3/W4 gains across four MoE models—lifting zero-shot accuracy by up to +6.3 points and cutting Mixtral perplexity from 6.28 to 4.95, especially under out-of-distribution C4 evaluation.
\end{itemize}

\section{Related Work}
\subsection{Mixture-of-Experts Architectures}
Mixture-of-Experts (MoE)~\cite{jacobs1991adaptive} architectures scale model capacity by replacing the dense feed-forward layer with a collection of parallel experts and activating only a small subset per token. The idea originates from sparsely-gated MoE~\cite{shazeer2017outrageously} and was refined by Switch Transformer~\cite{fedus2022switch} and GShard~\cite{lepikhin2020gshard}, which introduced top-$K$ routing and load-balancing losses to enable trillion-parameter training.
Recent MoE LLMs vary widely in expert-pool size and routing density, ranging from small-pool designs like Mixtral~\cite{Mixtral} and GPT-OSS~\cite{gpt-oss} to large-pool models such as DeepSeek-V2/V3~\cite{deepseekv2,DeepSeek-V3} and Qwen-MoE~\cite{qwen3}, while recent works also exploit this sparsity to skip redundant experts at inference~\cite{xu_ace}.
Across these designs, the Router remains a Softmax classifier over expert weights, and the load imbalance inherent to learned routing persists as a structural property that becomes critical in the PTQ setting we address.

\subsection{Post-training quantization}
Post-training quantization (PTQ) ~\cite{zhao2025quark, zhao2026specquant, zhao2026loopquant}, compresses a pre-trained linear layer $\bm{Y} = \bm{W}\bm{X}$ by replacing its weight with a low-bit approximation $\hat{\bm{W}}$ produced by the quantizer
\begin{equation}    
\mathcal{Q}(\bm{W}) \;=\; \operatorname{clamp}\!\left(\left\lfloor \frac{\bm{W}}{\bm{s}}\right\rceil,\, q_{\min},\, q_{\max}\right)
\end{equation}
where $\bm{s}$ is the per-channel scale and $[q_{\min}, q_{\max}]$ is the representable range. The standard PTQ objective minimizes the output reconstruction error on calibration inputs $\bm{X}$:
\begin{equation}
\mathcal{L}(\hat{\bm{W}}) \;=\; \bigl\|\bm{W}\bm{X} - \hat{\bm{W}}\bm{X}\bigr\|_F^2. 
\end{equation}
The Hessian of this objective with respect to $\hat{\bm{W}}$ is
\begin{equation}
    \bm{H} \;=\; \bm{X}\bm{X}^\top
\end{equation}
which dictates how quantization error is allocated across weight columns. GPTQ~\cite{frantar2022gptq} exploits this structure by quantizing one column at a time and using $\bm{H}^{-1}$ to compensate subsequent columns for the introduced error. Subsequent works refine this framework along different axes: AWQ~\cite{lin2024awq} applies activation-aware per-channel scaling, GPTAQ~\cite{li2025gptaq} introduces asymmetric activation handling, and GPTVQ~\cite{van2024gptvq,xu2026cos} replaces scalar quantization with vector quantization. 
Other efforts further extend PTQ via compensation ~\cite{Wen_2026_CVPR, zhao2026all}.
Despite these differences, all of these methods depend critically on how well the calibration inputs $\bm{X}$ represent the layer's true input distribution, an assumption that becomes especially fragile in MoE.

\subsection{Quantization for Mixture-of-Experts Models}
Recent work extends PTQ to MoE along two directions. The first targets calibration data: LLM-QAT~\cite{liu2024llm} generates synthetic sequences via auto-regressive decoding but offers no per-expert coverage guarantee; MoEQuant~\cite{hu2025moequant} enforces expert balance through constrained beam search, yet corpus construction alone takes roughly two days on 2xA100 for Qwen2-57B-A14B; EAQuant~\cite{fu2025eaquant} supplements calibration with extra Wiki samples, but structural routing imbalance persists and the Hessians remain tied to a single corpus. The second direction targets quantization-induced degradation, with MiLo~\cite{huang2025milo} introducing low-rank compensators and CodeQuant~\cite{yin2026codequant} combining rotation-based smoothing with clustering-centroid absorption, both at the cost of additional inference overhead. None of these methods addresses the structural problems we identify: starvation persists because additional data does not change where the Router sends tokens, and a single corpus still captures only part of each expert's activation directions, regardless of how that corpus is constructed.

\begin{figure}[t]
  \includegraphics[width=\linewidth]{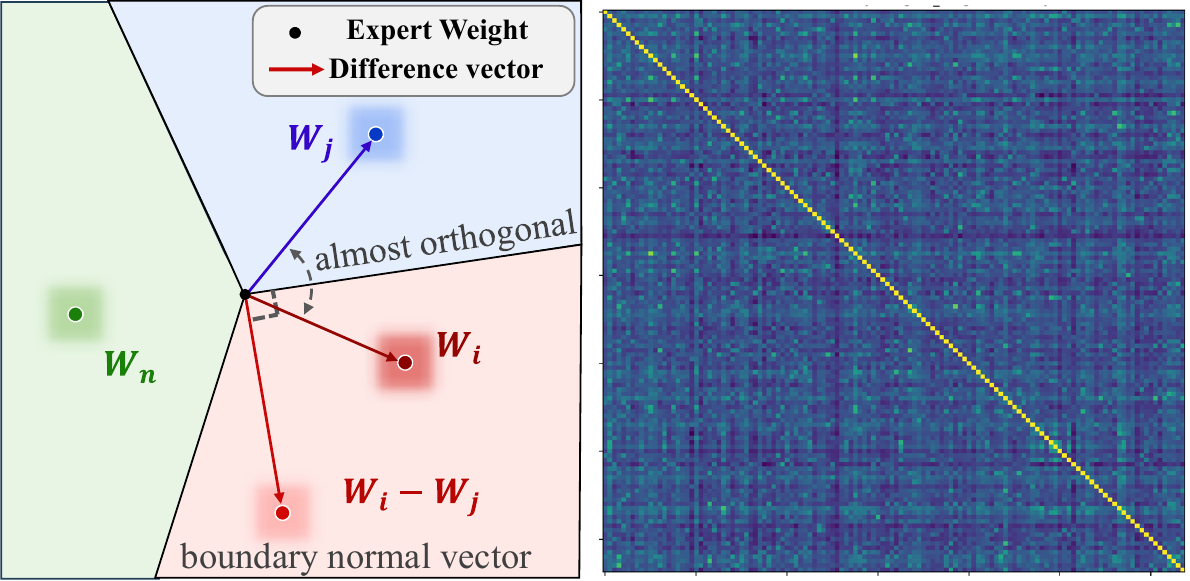}
  \caption{
  \textbf{Left}: Router weights partition the hidden space expert-specific regions; the difference vector $w_i - w_j$ is the normal of the $i-j$ boundary and points into expert $i$'s region, so tokens along it route to expert $i$. \textbf{Right}: pairwise cosine similarity of Router weights (Qwen3-30B-A3B). The diagonal dominates while off-diagonal entries stay small and positive, the shared component that $w_i - w_j$ cancels.}
  \label{fig:3.Voronoi}
\end{figure}

\section{Methodology}
% \label{sec:method}
In this section, we introduce FEED, a calibration algorithm that synthesizes tokens from the Router's weights to give starved experts reliable Hessian samples. We start by showing that the Router's weight differences $w_i - w_j$ are the decision-boundary normals between experts, giving a data-agnostic direction that the Router assigns to the target expert. Next, we apply an RMSNorm transform that brings these vectors into the Router's input space in magnitude, turning them into calibration tokens. Finally, we present a threshold-based construction that applies FEED across both starvation- and corpus-bias regimes through a single parameter.

\subsection{Vector Difference}
\label{sec:Vector Difference}
\begin{figure*}[th]
  \centering
  \includegraphics[width=.8\linewidth]{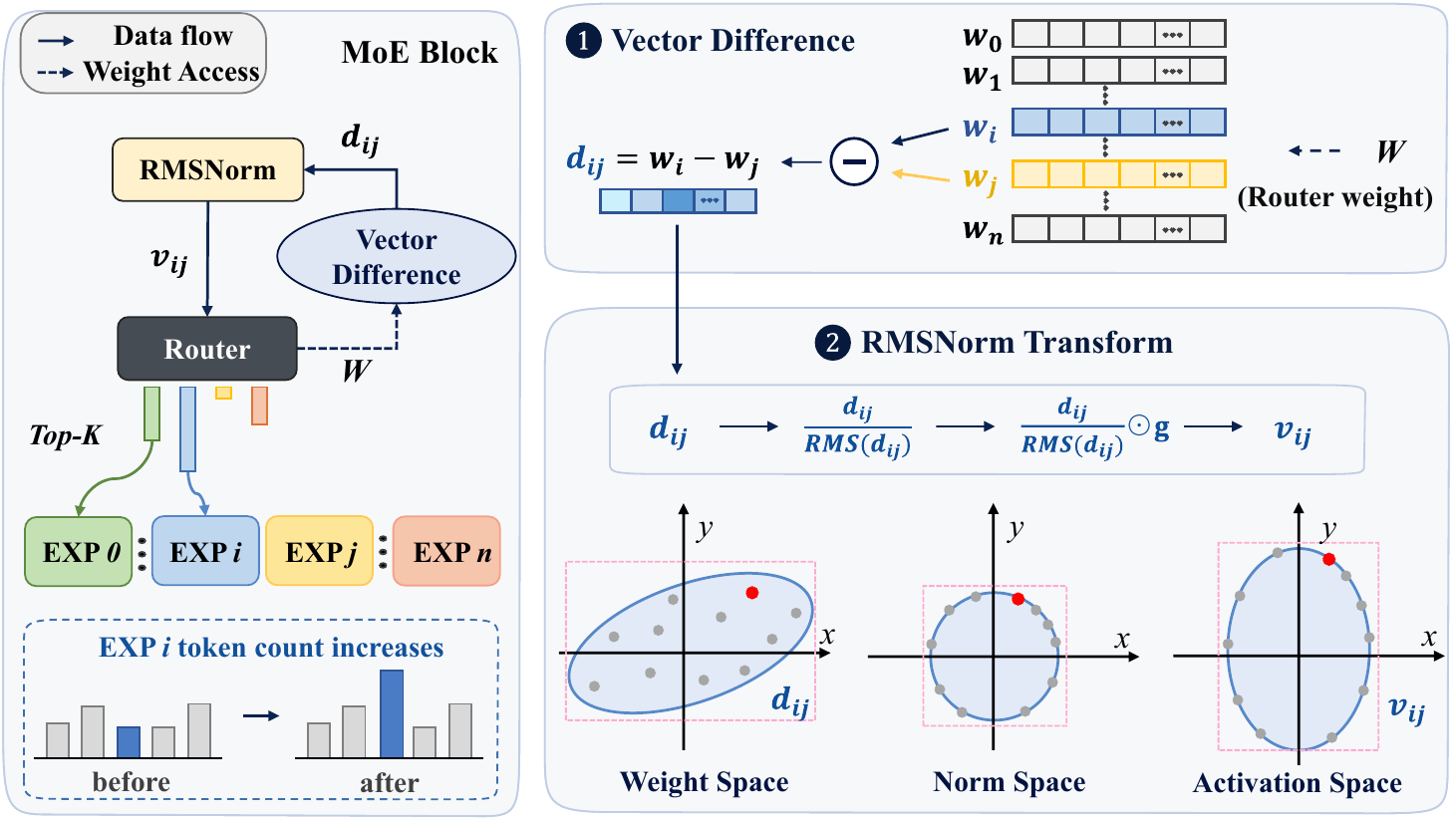}
  \caption{
   The FEED framework illustrated for a starved expert \(i\). (1) FEED extracts the Router weight rows \(w_i\) and \(w_j\), computing their difference \(d_{ij}=w_i-w_j\) as the normal vector of the decision boundary between experts \(i\) and \(j\). (2) RMSNorm Transform maps \(d_{ij}\) from weight space to activation space, aligning it with hidden states. The resulting synthetic token \(v_{ij}\) is routed to expert \(i\) under Top-\(K\) routing while also activating its \(K-1\) neighboring experts, increasing expert \(i\)'s calibration token count (bottom-left inset). 
   } 
  \label{fig:frame}
\end{figure*}

\paragraph{Router Gradient}
Our goal is to synthesize a token $v$ that the Router assigns to a target expert $i$. Since the Router selects experts by their relative scores under a softmax, the routing probability of $v$ to expert $i$ is
\begin{equation}
    \label{eq:1.softmax}
    P(i \mid v) = \frac{\exp(v^\top w_i)}{\sum_{j=1}^{N} \exp(v^\top w_j)}.  
\end{equation}
Routing $v$ to expert $i$ therefore requires $v^\top w_i$ to dominate all competing scores ${v^\top w_j}$, not merely to be large in absolute terms. This leads us to maximizes expert $i$'s routing likelihood,
\begin{equation}
    \label{eq:log-likelihood}
    \mathcal{L}_i(v) = v^\top w_i - \log \sum\nolimits_{j=1}^{N} \exp(v^\top w_j).  
\end{equation}
The first term drives $v$ toward $w_i$, while the log-partition term penalizes alignment with all experts proportionally to their routing scores. The optimal $v$ balances the two, rather than maximizing $v^\top w_i$ in isolation. Differentiating $\mathcal{L}_i(v)$ with respect to $v$ yields:
\begin{equation}
    \label{eq:gradient}
    \nabla_v \mathcal{L}_i(v) = \sum\nolimits_{j=1}^{N} P(j \mid v)(w_i - w_j).
\end{equation}
This decomposition shows that the routing gradient toward expert $i$ is a probability-weighted combination of pairwise difference vectors $w_i-w_j$. Each difference vector captures how expert $i$ is separated from a specific competing expert $j$, while the full gradient aggregates all such pairwise relations into a single input-dependent direction.

\paragraph{Pairwise Gradient Decomposition} 
Although the gradient provides a valid ascent direction toward expert $i$, it depends on the current input $v$ through the routing probabilities $P(j\mid v)$, and thus admits no closed form that can be evaluated independently of $v$. 
Its individual components, however, are input-independent: each $w_i - w_j$ is the normal vector of the pairwise decision boundary between experts $i$ and $j$ and points from $w_j$'s region toward $w_i$'s, as illustrated in Figure~\ref{fig:3.Voronoi} (left). Each component is computable from the Router weights alone.
We therefore replace the input-dependent gradient with its set of pairwise components:
\begin{equation}
    \mathcal{D}_i = \{\, w_i - w_j \mid j \neq i \,\}.
\end{equation}
This discretization removes the dependence on any specific calibration input, and preserves one distinct routing direction per competing expert rather than collapsing them into a single average. The resulting set is a data-independent representation of the Router geometry around expert $i$.

It remains to verify that each $d_{ij} = w_i - w_j$ is routed to its target expert. Under the linear Router score 
\begin{equation}
    s_k(v) = v^\top w_k,
\end{equation}
the score of $d_{ij}$ on expert $k$ is $s_k(d_{ij}) = w_i^\top w_k - w_j^\top w_k$, which depends on the difference between the correlation profiles of experts $i$ and $j$ with $k$, not on their absolute correlations. As Figure~\ref{fig:3.Voronoi} (right) shows, trained Router weights are not orthogonal but share a substantial common component: off-diagonal similarities are uniformly positive while the diagonal self-similarities dominate. For an unrelated expert $k$, the two correlations $w_i^\top w_k$ and $w_j^\top w_k$ both carry this shared component and largely cancel, leaving $s_k(d_{ij}) \approx 0$. The target and subtracted experts, by contrast, retain their self-similarity, giving a strictly positive margin 
\begin{equation}
    s_i(d_{ij}) - s_j(d_{ij}) = ||w_i - w_j||_2^2 > 0, 
\end{equation} 
and, since $w_j^\top w_i < ||w_i||_2^2$ under the same diagonal dominance, the target score $s_i(d_{ij}) = ||w_i||_2^2 - w_j^\top w_i$ remains large and positive. Expert $i$ thus outscores both the subtracted expert $j$ and every unrelated expert $k$, so $d_{ij}$ is routed to expert $i$. Notably, this does not rely on orthogonal Router weights: it arises from cancelling the shared correlation component while preserving the pairwise discriminative direction between experts $i$ and $j$.

\subsection{RMSNorm Transform}
The difference vectors ${D}_i$  are routed to their target experts, but they are not yet usable as Hessian samples. To serve as effective calibration inputs, they must match real hidden states not only in direction but also in scale. Real inputs to the Router carry structure on two levels: First, \emph{magnitude}: $v_{ij}$ must match the scale of real hidden states, since the scale of a token determines its contribution $vv^T$ to the Hessian. Second, \emph{routing}: the transform must not destroy the routing property. We address the two in turn.

\paragraph{Magnitude requirement.} Every real hidden state passes through an RMSNorm layer before reaching the Router:
\begin{equation}
x_{\text{norm}} = \frac{x}{\text{RMS}(x)} \odot g, 
\end{equation}
where $\text{RMS}(x) = \sqrt{\frac{1}{d} \sum_{l=1}^d x_l^2}$ and  $g \in \mathbb{R}^d$ is the learnable scaling gain.
Since all real inputs that the Router sees are transformed in this way, our synthetic tokens should follow the same transformation. Treating $w_i - w_j$ as an unnormalized synthetic token, we apply the same RMSNorm operation to obtain the final calibration token: 
\begin{equation}
    \label{eq:vij}
    v_{ij} = \text{RMSNorm}(d_{ij}) = \frac{d_{ij}}{\text{RMS}(d_{ij})} \odot g, 
\end{equation}
where $d_{ij} \in {D}_i $ . Figure~\ref{fig:frame} (right) illustrates the two stages of this transform. In weight space, the raw differences $d_{ij}$ occupy an anisotropic region whose scale varies across directions. Dividing by $\text{RMS}(d_{ij})$ maps them onto a common sphere (norm space), discarding the original per-vector norm so that every $v_{ij}$ carries the same magnitude as a normalized hidden state. The gain $g$ then reshapes this sphere into the anisotropic geometry of the real activation space, matching the coordinate-wise scale that the Router actually sees. After this transform, $v_{ij}$ is aligned with real hidden states in magnitude by construction. 

\begin{table}[t]
\centering
\label{tab:table_1_hit}

\small

\begin{tabular}{l c c c c}
\toprule
\textbf{Model} & \textbf{Layer} &\textbf{ Hit@K(\%)} & \textbf{Min} & \textbf{Median} \\
\midrule

\multirow{3}{*}{Qwen3-30B-A3B}
                & 0  & 99.99 & 213 & 474 \\
               & 24 & 99.98 & 166 & 946 \\
               & 47 & 99.69 & 171 & 942 \\\midrule

\multirow{3}{*}{Qwen2-57B-A14B}
                & 0  & 100 & 142 & 474 \\
               & 12 & 81.49 & 76  & 252 \\
               & 27 & 100 & 161 & 502 \\\bottomrule

\end{tabular}

\caption{
Routing validity after the full RMSNorm transformation. Hit@K measures the fraction of transformed vectors $v_{ij}$ whose target expert $i$ appears in the Top-$K$ Router output. Min and Median report the number of verified synthetic tokens received per expert.
}
\end{table}

\paragraph{Routing preservation} While Eq.~\ref{eq:vij} resolves the magnitude, it also alters the angular structure that Section Vector Difference relied on for correct routing. The transform has two components, and they behave differently.
The scalar normalization $1/RMS(d_{ij})$ is harmless. It multiplies every Router score by the same positive constant,
\begin{equation}
    \arg\max_k \, s_k\!\left(\tfrac{d_{ij}}{\text{RMS}(d_{ij})}\right) = \arg\max_k \, s_k(d_{ij}) = i.
\end{equation}
Thus, scalar RMS normalization preserves the routing assignment of the original difference vector exactly.
The learnable gain $g$, however, performs coordinate-wise rescaling and does not generally preserve the Euclidean direction. We therefore do not assume that the full RMSNorm transformation is routing-invariant. Instead, FEED treats each transformed vector $v_{ij}$ as a candidate and verifies it using the original Router. A vector is retained for expert $i$ only when 
 \begin{equation}
\label{eq:verify}
    i \in \text{TopKRouter}(v_{ij}).
\end{equation}
This gives a clear division of roles. The scalar normalization aligns the global magnitude without changing the Router ranking. The gain maps the vector into the coordinate-wise scale seen by real Router inputs. Since this gain may introduce angular distortion, its effect is not assumed away; it is checked explicitly by the Router. Consequently, the final validity of every retained synthetic token is guaranteed by the model’s own routing decision.

Empirically, the gain introduces limited routing distortion. As shown in Table 1, the target expert remains in the Top-K routing set for over (99.6\%) of transformed vectors on Qwen3, and Qwen2 also maintains high hit rates except for one weaker layer. After Router verification, coverage remains sufficient: even the least-covered expert receives at least 166 verified tokens on Qwen3 and 76 on Qwen2, exceeding the number of experts in each model. Thus, the gain does not collapse the routing signal, and the final validity of retained vectors is ensured by Router verification.
 
% \begin{algorithm}[t]
% \begin{spacing}{1.05}
% % \caption{FEED: Feeding Expert-starved layers via Expert Differencing}
% \caption{FEED}
% \footnotesize
% \label{algo:boundary_aware_calibration}
% \renewcommand\algorithmicrequire{\textbf{Input}:}
% \renewcommand\algorithmicensure{\textbf{Output}:}
% \begin{algorithmic}[1]

% \REQUIRE MoE layer $L$, router gate weights $\{W_i\}_{i=1}^{E}$, RMSNorm gain $g$, expert-wise real calibration sets $\{\mathcal{D}_i^{\mathrm{real}}\}_{i=1}^{E}$, token threshold $\tau$
% \ENSURE Expert-wise augmented calibration sets $\{\mathcal{D}_i^{\mathrm{calib}}\}_{i=1}^{E}$

% \STATE Initialize $\mathcal{D}_i^{\mathrm{syn}} \leftarrow \emptyset$ for each expert $i$

% \FOR{each expert $i = 1,\ldots,E$}
%     \FOR{each neighbor expert $j \in \mathcal{N}(i)$}
%         \STATE $d_{ij} \leftarrow W_i - W_j$
%         \STATE $v_{ij} \leftarrow \mathrm{RMSNorm}(d_{ij}; g)$
%         \STATE $\mathcal{T}_K(v_{ij}) \leftarrow \mathrm{TopK}\big(\mathrm{Router}(v_{ij})\big)$
%         \FOR{each expert $e \in \mathcal{T}_K(v_{ij})$}
%             \STATE $\mathcal{D}_e^{\mathrm{syn}} \leftarrow \mathcal{D}_e^{\mathrm{syn}} \cup \{v_{ij}\}$
%         \ENDFOR
%     \ENDFOR
% \ENDFOR

% \FOR{each expert $i = 1,\ldots,E$}
%     \IF{$len(\mathcal{D}_i^{\mathrm{real}}) < \tau$}
%         \STATE $\mathcal{D}_i^{\mathrm{calib}} \leftarrow \mathcal{D}_i^{\mathrm{real}} \cup \mathcal{D}_i^{\mathrm{syn}}$
%     \ELSE
%         \STATE $\mathcal{D}_i^{\mathrm{calib}} \leftarrow \mathcal{D}_i^{\mathrm{real}}$
%     \ENDIF
% \ENDFOR

% \end{algorithmic}
% \end{spacing}
% \end{algorithm}

\begin{algorithm}[tb]
\caption{FEED algorithm}
\label{algo:boundary_aware_calibration}
\textbf{Input}: MoE layer $L$, router gate weights $\{W_i\}_{i=1}^{E}$, RMSNorm gain $g$, expert-wise real calibration sets $\{\mathcal{D}_i^{\mathrm{real}}\}_{i=1}^{E}$, token threshold $\tau$\\
\textbf{Output}: Expert-wise augmented calibration sets $\{\mathcal{D}_i^{\mathrm{calib}}\}_{i=1}^{E}$
\begin{algorithmic}[1] %[1] enables line numbers
\STATE Initialize $\mathcal{D}_i^{\mathrm{syn}} \leftarrow \emptyset$ for each expert $i$.
\FOR{each expert $i = 1,\ldots,E$}
    \FOR{each neighbor expert $j$}
        \STATE $d_{ij} \leftarrow W_i - W_j$
        \STATE $v_{ij} \leftarrow \mathrm{RMSNorm}(d_{ij}; g)$
        \STATE $\mathcal{T}_K(v_{ij}) \leftarrow \mathrm{TopK}\big(\mathrm{Router}(v_{ij})\big)$
        \FOR{each expert $e \in \mathcal{T}_K(v_{ij})$}
            \STATE $\mathcal{D}_e^{\mathrm{syn}} \leftarrow \mathcal{D}_e^{\mathrm{syn}} \cup \{v_{ij}\}$
        \ENDFOR
    \ENDFOR
\ENDFOR

\FOR{each expert $i = 1,\ldots,E$}
    \IF{$len(\mathcal{D}_i^{\mathrm{real}}) < \tau$}
        \STATE $\mathcal{D}_i^{\mathrm{calib}} \leftarrow \mathcal{D}_i^{\mathrm{real}} \cup \mathcal{D}_i^{\mathrm{syn}}$
    \ELSE
        \STATE $\mathcal{D}_i^{\mathrm{calib}} \leftarrow \mathcal{D}_i^{\mathrm{real}}$
    \ENDIF
\ENDFOR
\end{algorithmic}
\end{algorithm}

\begin{table*}[t]
\centering
% \small
\setlength{\tabcolsep}{3pt}

\begin{tabular}{
l|
ccc|
ccc|
ccc|
c
}
\toprule

& \multicolumn{3}{c|}{\textbf{Qwen3-30B-A3B}}
& \multicolumn{3}{c|}{\textbf{Qwen2-57B-A14B}}
& \multicolumn{3}{c|}{\textbf{Mixtral-8$\times$7B-v0.1}}
& \textbf{GPT-OSS-20B}
\\

\cmidrule(lr){2-4}
\cmidrule(lr){5-7}
\cmidrule(lr){8-10}
\cmidrule(lr){11-11}

\textbf{Method}
& \textbf{Wiki2($\downarrow$)} & \textbf{C4($\downarrow$)} & \textbf{Avg.($\uparrow$)}
& \textbf{Wiki2($\downarrow$)} & \textbf{C4($\downarrow$)} & \textbf{Avg.($\uparrow$)}
& \textbf{Wiki2($\downarrow$)} & \textbf{C4($\downarrow$)} & \textbf{Avg.($\uparrow$)}
& \textbf{Avg.($\uparrow$)}
\\
\midrule

FP
& 8.70 & 12.31 & 70.21
& 6.08 & 8.83 & 69.70
& 3.84 & 6.97 & 74.77
& 57.08
\\

\midrule

RTN
& $7\times10^{4}$ & $1\times10^{5}$ & 30.61
& 34.36 & 42.11 & 45.93
& $4\times10^{4}$ & $5\times10^{4}$ & 30.78
& 44.81
\\

LLM-QAT
& 21.96 & 27.17 & 53.03
& 9.66 & 13.82 & 63.86
& 7.63 & 10.89 & 61.02
& 52.80
\\

MoEQuant
& 20.24 & 25.37 & 49.12
& 15.69 & 22.24 & 51.98
& 8.30 & 11.81 & 58.91
& 51.88
\\

MoEQuant + FEED
& 20.21 & \textbf{25.08} & 52.94
& 10.24 & 14.82 & 61.84
& 10.08 & 13.35 & 68.07
& 52.81
\\

GPTQ
& 20.70 & 30.79 & 47.94
& \textbf{7.55} & 13.06 & 65.05
& 6.28 & 10.69 & 62.60
& 52.51
\\

GPTQ + FEED
& \textbf{17.72} & 27.04 & \textbf{53.98}
& 7.58 & \textbf{12.29} & \textbf{66.01}
& \textbf{4.95} & \textbf{8.63} & \textbf{68.93}
& \textbf{53.17}
\\

\bottomrule
\end{tabular}

\caption{
3-bit weight-only quantization results on four MoE models.
Wiki2 and C4 report perplexity ($\downarrow$), while Avg.\ reports the average zero-shot accuracy ($\uparrow$).
For GPT-OSS, only Avg.\ is reported because its hybrid autoregressive reasoning architecture makes perplexity an unreliable evaluation metric.
Best quantized results are shown in bold.
}

\label{tab:main_results_small}
\end{table*}

\subsection{Threshold-Based Calibration Construction}
\label{sec:threshold}
After constructing and verifying the synthetic candidates, we use them to augment the expert-wise calibration sets for GPTQ. Let $\mathcal{D}_i^{\text\{real\}}$ denote the real calibration tokens routed to expert $i$, and let $n_i = |\mathcal{D}_i^{\text{real}}|$. Since GPTQ estimates the expert Hessian from these routed activations, experts with few calibration samples tend to obtain unreliable Hessian estimates. This issue is particularly severe in large-pool MoE models, where Router imbalance leaves many experts under-covered. In contrast, smaller-pool models generally provide sufficient calibration samples for every expert, but their Hessians may still become overly specialized to the calibration corpus. In both cases, the Router-derived synthetic tokens provide a complementary, corpus-independent calibration signal.
To determine whether an expert should be augmented, we adopt a simple threshold rule:
\begin{equation}
 \mathrm{Augment}(i) = \begin{cases} \text{True}, & n_i < \tau, \\ \text{False}, & \text{otherwise,} \end{cases}    
\end{equation}
where $\tau$ controls the amount of augmentation. For large-pool models, $\tau$ is chosen to augment only genuinely under-covered experts. For smaller-pool models, $\tau$ can be set sufficiently large so that every expert is augmented, allowing the synthetic tokens to act as a structural regularizer against corpus-specific calibration bias. The same threshold therefore adapts to both expert-starvation and corpus-bias scenarios.

For every augmented expert, we preserve all real calibration tokens and simply append the verified synthetic tokens:
\begin{equation}
    \mathcal{D}_i^{\text{calib}} \;=\; \mathcal{D}_i^{\text{real}} \cup \mathcal{D}_i^{\text{syn}}.
\end{equation}
Here, $D_i^{real}$ anchors the Hessian to the activation distribution observed in the calibration corpus, while $D_i^{syn}$ supplies Router-derived boundary directions that real calibration data rarely covers.
The synthetic set is built through explicit Router verification. Each candidate $v_ij$ is passed through the original Router to obtain its Top-K assignment, and is added only to the experts the Router actually selects:
\begin{equation}
    \mathcal{D}_k^{\text{syn}} \;\leftarrow\; \mathcal{D}_k^{\text{syn}} \cup \{v_{ij}\} \quad \forall\, k \in \mathrm{TopK}_{\text{Router}}(v_{ij}).
\end{equation}
Because assignment follows the Router's own decision, every synthetic vector is placed with an expert that would genuinely receive it at inference time. Each verified vector can also serve up to $K$ experts at once, so $N-1$ pairwise constructions per target expert already provide broad coverage of the layer. The complete procedure is summarized in Algorithm~\ref{algo:boundary_aware_calibration}.

% \begin{table}[t]
% \small
% \centering
% \setlength{\tabcolsep}{4pt}

% \begin{tabular}{l l c c}
% \toprule
% \textbf{Model} & \textbf{Method} & \textbf{MMLU} & \textbf{GSM8K} \\
% \midrule

% \multirow{6}{*}{Qwen3-30B-A3B}
% & FP        & 77.92 & 27.98 \\
% & RTN       & 25.13 & 0.08 \\
% & LLM-QAT   & 43.24 & 2.64 \\
% & GPTQ      & 44.08 & 1.14 \\
% & GPTQ+Ours & \textbf{46.73} & 3.94 \\
% & MoEQuant  & 41.28 & \textbf{10.84} \\

% \midrule

% \multirow{6}{*}{Qwen2-57B-A14B}
% & FP        & 73.86 & 26.08 \\
% & RTN       & 31.48 & 1.82 \\
% & LLM-QAT   & 63.29 & 21.68 \\
% & GPTQ      & 61.02 & 16.00 \\
% & GPTQ+Ours & \textbf{64.01} & \textbf{22.29} \\
% & MoEQuant  & 39.77 & 1.67 \\

% \midrule

% \multirow{6}{*}{GPT-OSS-20B}
% & FP        & 56.36 & 23.73 \\
% & RTN       & 34.32 & 3.34 \\
% & LLM-QAT   & 48.09 & 16.60 \\
% & GPTQ      & 42.26 & 9.63 \\
% & GPTQ+Ours & \textbf{48.79} & 10.16 \\
% & MoEQuant  & 48.19 & \textbf{17.82} \\

% \midrule

% \multirow{6}{*}{Mixtral-8x7B-v0.1}
% & FP        & 68.06 & 30.40 \\
% & RTN       & 25.99 & 1.74 \\
% & LLM-QAT   & 49.39 & 2.12 \\
% & GPTQ      & 47.02 & 3.49 \\
% & GPTQ+Ours & \textbf{56.20} & \textbf{13.04} \\
% & MoEQuant  & 49.38 & 3.49 \\

% \bottomrule
% \end{tabular}

% \caption{Comparison of different quantization methods on MMLU and GSM8K.}
% \label{tab:MMLU}
% \end{table}

\begin{table*}[t]
\small
\centering
\setlength{\tabcolsep}{3pt}

\begin{tabular}{l|cc|cc|cc|cc}
\toprule

& \multicolumn{2}{c|}{\textbf{Qwen3-30B}}
& \multicolumn{2}{c|}{\textbf{Qwen2-57B}}
& \multicolumn{2}{c|}{\textbf{Mixtral-8$\times$7B}}
& \multicolumn{2}{c}{\textbf{GPT-OSS-20B}}
\\

\cmidrule(lr){2-3}
\cmidrule(lr){4-5}
\cmidrule(lr){6-7}
\cmidrule(lr){8-9}

\textbf{Method}
& \textbf{MMLU}
& \textbf{GSM8K}
& \textbf{MMLU}
& \textbf{GSM8K}
& \textbf{MMLU}
& \textbf{GSM8K}
& \textbf{MMLU}
& \textbf{GSM8K}
\\

\midrule

FP
& 77.92 & 27.98
& 73.86 & 26.08
& 68.06 & 30.40
& 56.36 & 23.73
\\

RTN
& 25.13 & 0.08
& 31.48 & 1.82
& 25.99 & 1.74
& 34.32 & 3.34
\\

LLM-QAT
& 43.24 & 2.64
& 63.29 & 21.68
& 49.39 & 2.12
& 48.09 & 16.60
\\

GPTQ
& 44.08 & 1.14
& 61.02 & 16.00
& 47.02 & 3.49
& 42.26 & 9.63
\\

MoEQuant
& 41.28 & \textbf{10.84}
& 39.77 & 1.67
& 49.38 & 3.49
& 48.19 & \textbf{17.82}
\\

GPTQ + FEED
& \textbf{46.73} & 3.94
& \textbf{64.01} & \textbf{22.29}
& \textbf{56.20} & \textbf{13.04}
& \textbf{48.79} & 10.16
\\

\bottomrule
\end{tabular}

\caption{Comparison of different 3-bit quantization methods on MMLU and GSM8K.}
\label{tab:mmlu}
\end{table*}

% A vector routed to expert k is, by definition, a valid input that expert k would receive at inference time, and is therefore a legitimate sample for its Hessian. A single $v_{ij}$ thus contributes to up to K experts at once, so generating N−1 vectors per starved expert covers the layer efficiently. The full procedure is summarized in Algorithm~\ref{algo:boundary_aware_calibration}.

% A single $v_{ij}$ thus contributes to $K$ experts at once, so generating $N - 1$ vectors per starved expert covers the layer efficiently. The full procedure is summarized in Algorithm~\ref{algo:boundary_aware_calibration}.

% \input{Table/table_2_simple}

\section{Experiments}
\subsection{Experiment Setup}
To validate the effectiveness of FEED, we conduct comprehensive experiments on a representative set of MoE architectures spanning both small and large expert pools: Mixtral  8$\times$7B~\cite{Mixtral}, GPT-OSS-20B~\cite{gpt-oss}, Qwen2-57B-A14B ~\cite{qwen2} and Qwen3-30B-A3B~\cite{qwen3}. These models cover diverse routing configurations and expert-pool sizes, enabling us to assess FEED across the two regimes discussed in Section~3.3. For calibration, we use 128 samples of length 2048 from the WikiText-2~\cite{merity2016pointer} training corpus following standard practice in PTQ literature. Quantization is performed at W3 precision throughout the main experiments to highlight FEED's behavior under aggressive low-bit settings.

\begin{table*}[t]
\centering
% \small
\setlength{\tabcolsep}{3pt}

\begin{tabular}{
l|
ccc|
ccc|
ccc|
c
}
\toprule

& \multicolumn{3}{c|}{\textbf{Qwen3-30B-A3B}}
& \multicolumn{3}{c|}{\textbf{Qwen2-57B-A14B}}
& \multicolumn{3}{c|}{\textbf{Mixtral-8$\times$7B-v0.1}}
& \textbf{GPT-OSS-20B}
\\

\cmidrule(lr){2-4}
\cmidrule(lr){5-7}
\cmidrule(lr){8-10}
\cmidrule(lr){11-11}

\textbf{Method}
& \textbf{Wiki2($\downarrow$)} & \textbf{C4($\downarrow$)} & \textbf{Avg.($\uparrow$)}
& \textbf{Wiki2($\downarrow$)} & \textbf{C4($\downarrow$)} & \textbf{Avg.($\uparrow$)}
& \textbf{Wiki2($\downarrow$)} & \textbf{C4($\downarrow$)} & \textbf{Avg.($\uparrow$)}
& \textbf{Avg.($\uparrow$)}
\\

\midrule

FP
& 8.70 & 12.31 & 70.21
& 6.08 & 8.83 & 69.70
& 3.84 & 6.97 & 74.77
& 57.08
\\
\midrule

RTN
& 10.44 & 14.22 & 64.47
& 7.94 & 11.37 & 65.79
& 5.00 & 8.15 & 70.62
& 52.97
\\

LLM-QAT
& 10.07 & 13.87 & 66.04
& 6.82 & 9.99 & 68.08
& 4.88 & 8.10 & 70.04
& 55.85
\\

MoEQuant
& 10.05 & 13.68 & 66.57
& 7.85 & 11.28 & 66.35
& 5.26 & 8.66 & 68.99
& 55.05
\\

MoEQuant + FEED
& 9.99 & 13.60 & 66.83
& 7.77 & 11.24 & 66.41
& 5.30 & 8.75 & 69.07
& 54.85
\\

GPTQ
& 9.26 & 13.17 & 67.59
& 6.51 & 9.83 & \textbf{69.81}
& 4.63 & 7.86 & 70.84
& 55.41
\\

GPTQ + FEED
& \textbf{9.27} & \textbf{13.13} &\textbf{ 68.01}
& \textbf{6.45} &\textbf{ 9.73} & 69.33
& \textbf{4.17} &\textbf{ 7.31} & \textbf{73.50}
& \textbf{55.73}
\\

\bottomrule
\end{tabular}

\caption{
4-bit weight-only quantization results on Qwen3, Qwen2, Mixtral and GPT-OSS models.}
\label{tab:4bit_results}
\end{table*}
\begin{table*}[!ht]
    \small
    % \makeatletter
    % \typeout{TABLE FONT SIZE=\f@size pt}
    % \makeatother

    \centering
    \setlength{\tabcolsep}{4pt}

    \begin{tabular}{l c c c @{\hspace{1.0cm}} l c c c}
    \toprule
    \multicolumn{4}{c}{Qwen3-30B-A3B}
    & \multicolumn{4}{c}{Qwen2-57B-A14B} \\
    \cmidrule(lr){1-4} \cmidrule(lr){5-8}

    \textbf{Threshold} & \textbf{Wiki2 ($\downarrow$)} & \textbf{C4 ($\downarrow$)} & \textbf{AVG. ($\uparrow$)}
    & \textbf{Threshold} & \textbf{Wiki2 ($\downarrow$)} & \textbf{C4 ($\downarrow$)} & \textbf{AVG. ($\uparrow$)} \\

    \midrule
    0 (GPTQ) & 20.70 & 30.79 & 47.94
    & 0 (GPTQ) & 7.55 & 13.06 & 65.05 \\

    \midrule
    16 & 17.32 & 27.69 & 52.63
    & 16 & 7.52 & 12.31 & 65.99 \\

    32 & 23.27 & 35.57 & 50.19
    & 32 & 7.50 & 12.33 & 65.24 \\

    64 & 17.72 & 27.04 & \textbf{53.98}
    & 64 & 7.48 & 12.41 & 65.21 \\

    128 & 17.91 & 28.04 & 53.45
    & 128 & 7.43 & 12.26 & 65.53 \\

    256 & 18.92 & 30.85 & 51.15
    & 256 & 7.42 & 12.18 & \textbf{66.01} \\

    512 & \textbf{16.42} & \textbf{25.32} & 53.56
    & 512 & \textbf{7.38} & \textbf{12.08} & 65.68 \\

    1024 & 18.15 & 28.10 & 51.58
    & 1024 & 7.58 & 12.29 & \textbf{66.01} \\

    2048 & 18.14 & 26.45 & 53.07
    & 2048 & 7.56 & 12.29 & 65.75 \\

    $\infty$ & 19.42 & 28.90 & 51.29
    & $\infty$ & 7.47 & 12.25 & 65.94 \\

    \bottomrule
    \end{tabular}

    \caption{Ablation study on different threshold settings.}
    \label{tab:threshold_ablation}
\end{table*}

We evaluate the quantized models on multiple axes. For language modeling, we report perplexity (PPL) on the WikiText-2 test set and the C4 validation set, where the latter serves as the out-of-distribution benchmark introduced in our analysis of corpus-biased calibration. For zero-shot reasoning, we use the LM Evaluation Harness~\cite{eval-harness} on 8 widely used benchmarks: ARC-challenge and ARC-easy ~\citep{allenai:arc}, BoolQ ~\citep{clark2019boolq}, HellaSwag ~\citep{zellers2019hellaswag}, Lambada ~\citep{paperno2016lambada}, OpenbookQA ~\citep{mihaylov2018openbookqa}, PIQA~\citep{bisk2020piqa}, and WinoGrande ~\citep{sakaguchi2021winogrande}. 
For more challenging tasks, we further evaluate 5-shot accuracy on MMLU~\cite{hendrycks2021ethics, hendryckstest2021} and GSM8K~\cite{cobbe2021gsm8k}. 

\begin{table}[ht]
    \small
    \centering

    \begin{tabular}{l l c c c}
    \toprule
    \textbf{Model} & \textbf{Method} & \textbf{Wiki2 ($\downarrow$)} & \textbf{C4 ($\downarrow$)} & \textbf{AVG. ($\uparrow$)} \\
    \midrule

    \multirow{2}{*}{Qwen3}
    & GPTQ & 27.02 & 30.72 & 50.17 \\
    & FEED & \textbf{21.24} & \textbf{26.05} & \textbf{52.23} \\

    \midrule

    \multirow{2}{*}{Qwen2}
    & GPTQ & 8.58 & 11.96 & 66.24 \\
    & FEED & \textbf{8.42} & \textbf{11.37} & \textbf{66.47} \\

    \midrule

    \multirow{2}{*}{Mixtral}
    & GPTQ & 7.78 & 10.30 & 62.46 \\
    & FEED & \textbf{5.57} & \textbf{8.34} & \textbf{68.68} \\

    \midrule

    \multirow{2}{*}{GPT-OSS}
    & GPTQ & -- & -- & 52.97 \\
    & FEED & -- & -- & \textbf{54.20} \\

    \bottomrule
    \end{tabular}

    \caption{3-bit quantization results calibrated on the C4 dataset. PPL omitted for GPT-OSS, see Table 2}
    \label{tab:c4_results}
\end{table}

\subsection{Main Results}
Table~\ref{tab:main_results_small} reports W3 quantization results on WikiText-2 calibration, with FEED applied on top of GPTQ and MoEQuant. Following Section Calibration Construction, we set $\tau = 1024$ for Qwen2 and $\tau = 64$ for Qwen3 (large pools, starvation-dominated) and $\tau = \infty$ for GPT-OSS and Mixtral (small pools, corpus-biased-dominated). FEED consistently improves both baselines across all four models. On Qwen3-30B-A3B, GPTQ's C4 perplexity drops from $30.79$ to $27.04$ and zero-shot average rises from $47.94$ to $53.98$ ($+6.04$). On Mixtral-8$\times$7B, GPTQ's WikiText-2 perplexity drops from $6.28$ to $4.95$ (close to FP's $3.84$) and zero-shot average rises from $62.60$ to $68.93$. On Qwen2, FEED yields a $9.86$-point gain on top of MoEQuant. 
These results validate both facets of FEED: for large-pool models, augmenting starved experts restores their Hessian estimation; for small-pool models, the boundary signals compensate for the limited direction coverage of a single corpus, most visible in the C4 column where Mixtral's PPL drops from 10.69 to 8.63. The size of the gain, however, tracks baseline degradation rather than pool size. FEED recovers 6.04 points on Qwen3 and 6.33 on Mixtral, where GPTQ loses 22.3 and 12.2 points from FP, while gains on Qwen2 and GPT-OSS are smaller (0.96 and 0.66) since GPTQ already stays within 5 points of FP. FEED thus contributes most where the calibration signal is weakest. One case trades perplexity for accuracy: on Mixtral, FEED lifts MoEQuant's zero-shot average by 9.16 points but raises its PPL. MoEQuant's beam-search corpus is optimized for expert balance rather than language modeling, so adding corpus-independent directions shifts the Hessian further from the WikiText distribution while improving downstream accuracy. Stacked on GPTQ, which calibrates on the corpus directly, FEED improves both metrics.We further evaluate quantized models on MMLU and GSM8K (Table~\ref{tab:mmlu}). We further verify that FEED remains effective at higher precision (W4) (Table~\ref{tab:4bit_results}).

\subsection{Robustness across Calibration Corpora}
To verify that FEED's gains are not tied to a specific calibration corpus, we re-run the main experiments using C4 as the calibration set, with results reported in Table~\ref{tab:c4_results}. FEED again outperforms GPTQ on every model. On Mixtral, FEED reduces WikiText-2 perplexity from $7.78$ to $5.57$ and lifts zero-shot average from $62.46$ to $68.68$ ($+6.22$), nearly matching the WikiText-2-calibrated result. The consistency across corpora confirms that FEED's improvements stem from corpus-independent boundary information rather than incidental alignment with any single dataset.

\subsection{Threshold Ablation}
Table~\ref{tab:threshold_ablation} sweeps the threshold $\tau$ on Qwen3 and Qwen2. Every $\tau$ improves over GPTQ on both models, with Qwen3 reaching its best at $\tau = 64$ (zero-shot $53.98$) and Qwen2 at $\tau \in \{256, 1024\}$ ($66.01$). The narrow performance spread shows that FEED's gain comes from the augmentation mechanism itself rather than from careful tuning, making it practically tuning-free.

\section{Conclusion}
We presented FEED, a plug-and-play calibration method addressing expert starvation and corpus-biased calibration in MoE post-training quantization. By transforming Router weight differences ($w_i - w_j$) via RMSNorm and verifying them with the Router, FEED provides corpus-independent Hessian signals without external data or training. Experiments across four MoE models show consistent accuracy and perplexity gains under W3/W4 quantization, particularly under out-of-distribution evaluation.
\clearpage

\section*{Acknowledgments}
This work was supported by the NSFC under Grant No. U24A20330, the Basic Research Program of Jiangsu under Grant No. BK20263020, and the Fundamental Research Funds for the Central Universities under Grant No. 30926WZCT202601009.

\bibliography{aaai2027}
\clearpage
\onecolumn
\section{Appendix}
\subsection{Appendix A: Router Weight Similarity}
\label{app:router_similarity}
To empirically validate the near-orthogonality assumption used in Section 3 (specifically, that $w_a^\top w_b \approx 0$ for $a \neq b$), we visualize the pairwise cosine similarity matrices of Router weights across MoE layers in Qwen3-30B-A3B and Qwen2-57B-A14B. Each cell $(i, j)$ in a heatmap shows $\mathrm{cos}(w_i, w_j)$, where $w_i$ and $w_j$ are the Router weight vectors of experts $i$ and $j$ in the same layer.

\begin{figure*}[h]
    \centering
    \begin{minipage}[b]{0.24\textwidth}
        \centering
        \includegraphics[width=\textwidth]{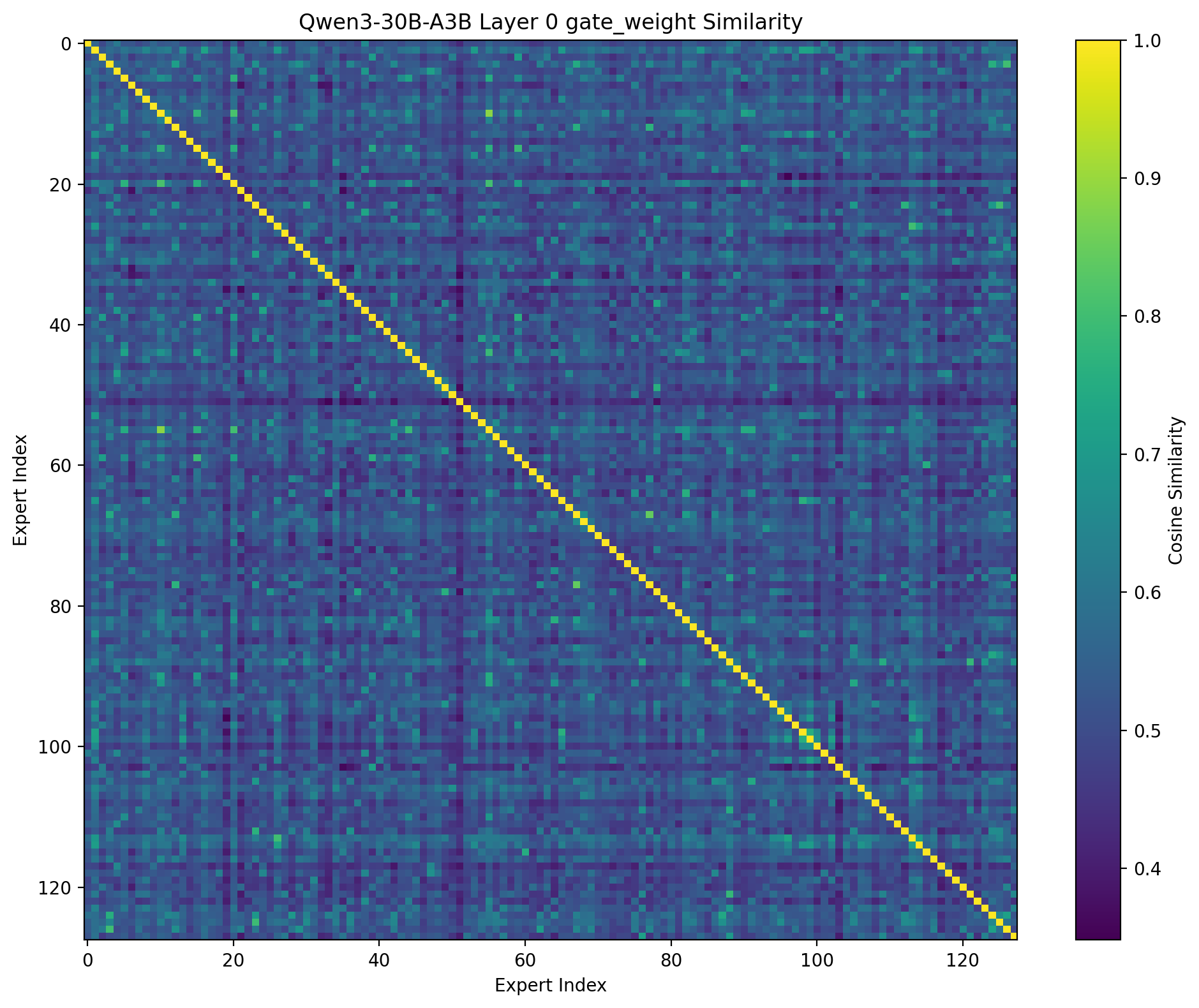}
        \subcaption{Qwen3, Layer 0}
    \end{minipage}
    \hfill
    \begin{minipage}[b]{0.24\textwidth}
        \centering
        \includegraphics[width=\textwidth]{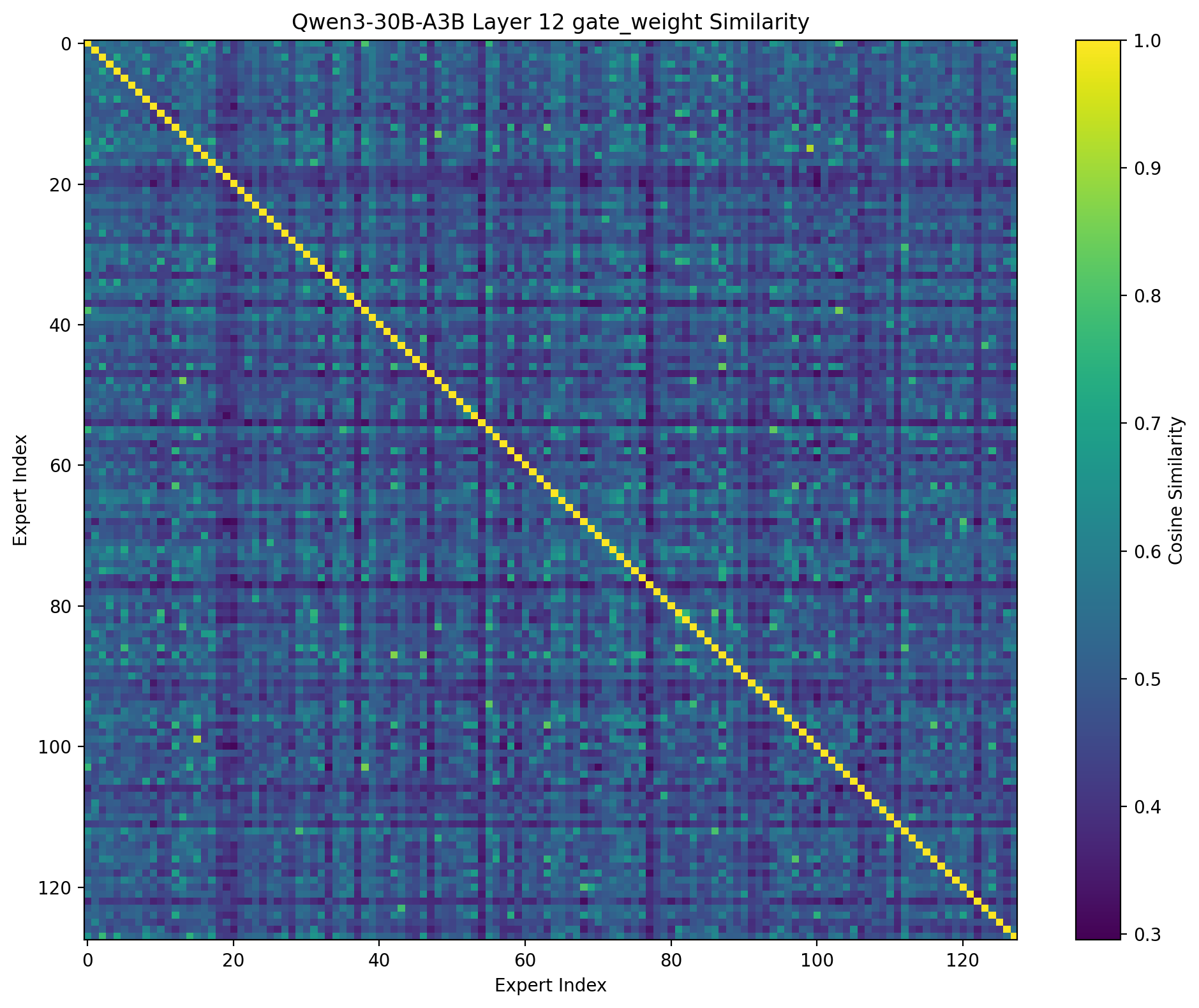}
        \subcaption{Qwen3, Layer 12}
    \end{minipage}
    \hfill
    \begin{minipage}[b]{0.24\textwidth}
        \centering
        \includegraphics[width=\textwidth]{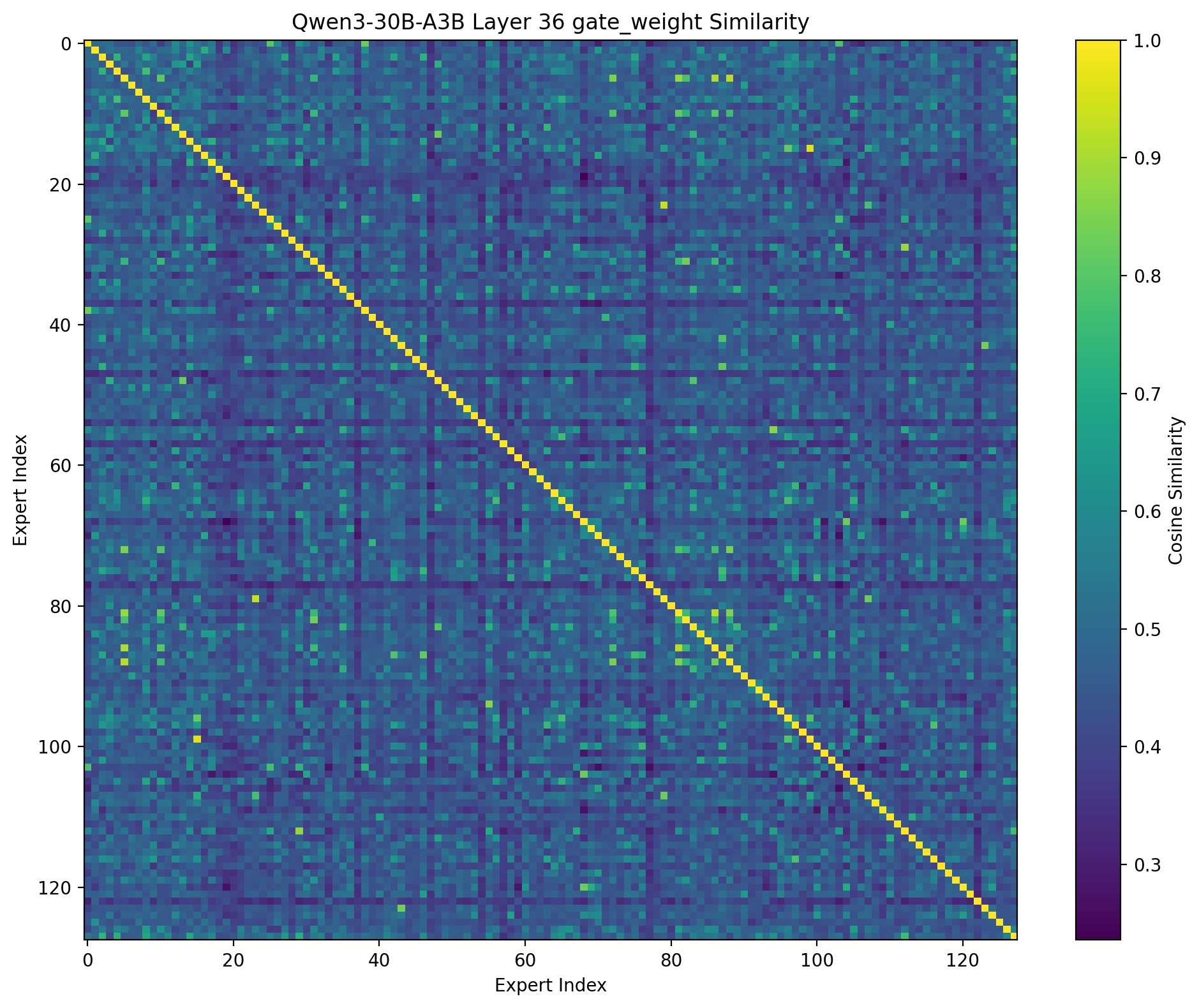}
        \subcaption{Qwen3, Layer 36}
    \end{minipage}
    \hfill
    \begin{minipage}[b]{0.24\textwidth}
        \centering
        \includegraphics[width=\textwidth]{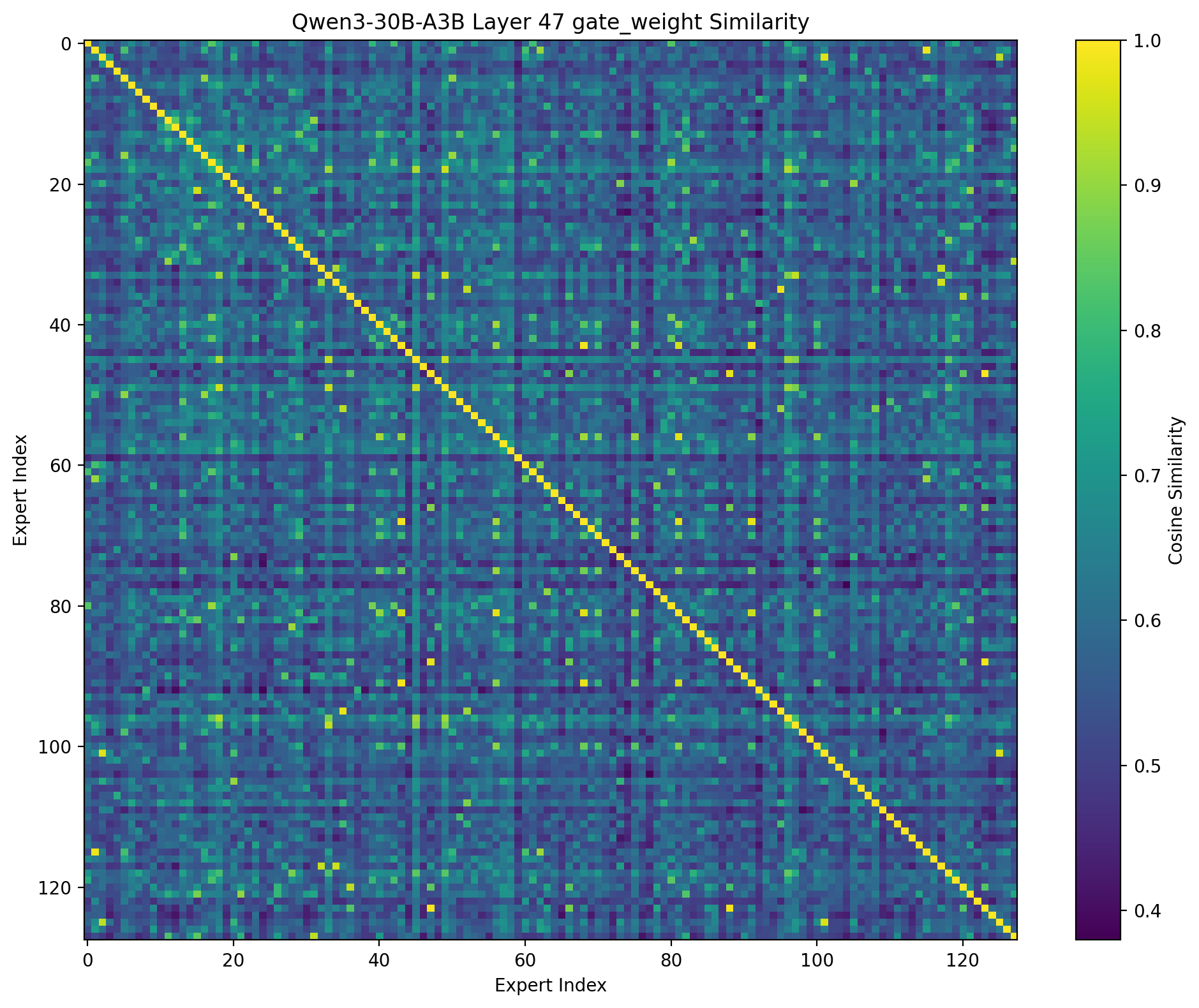}
        \subcaption{Qwen3, Layer 47}
    \end{minipage}
    \caption{Pairwise cosine similarity between Router weights on Qwen3-30B-A3B}
    \label{fig:router_similarity}
\end{figure*}

\begin{figure*}[h]
    \centering
    \begin{minipage}[b]{0.24\textwidth}
        \centering
        \includegraphics[width=\textwidth]{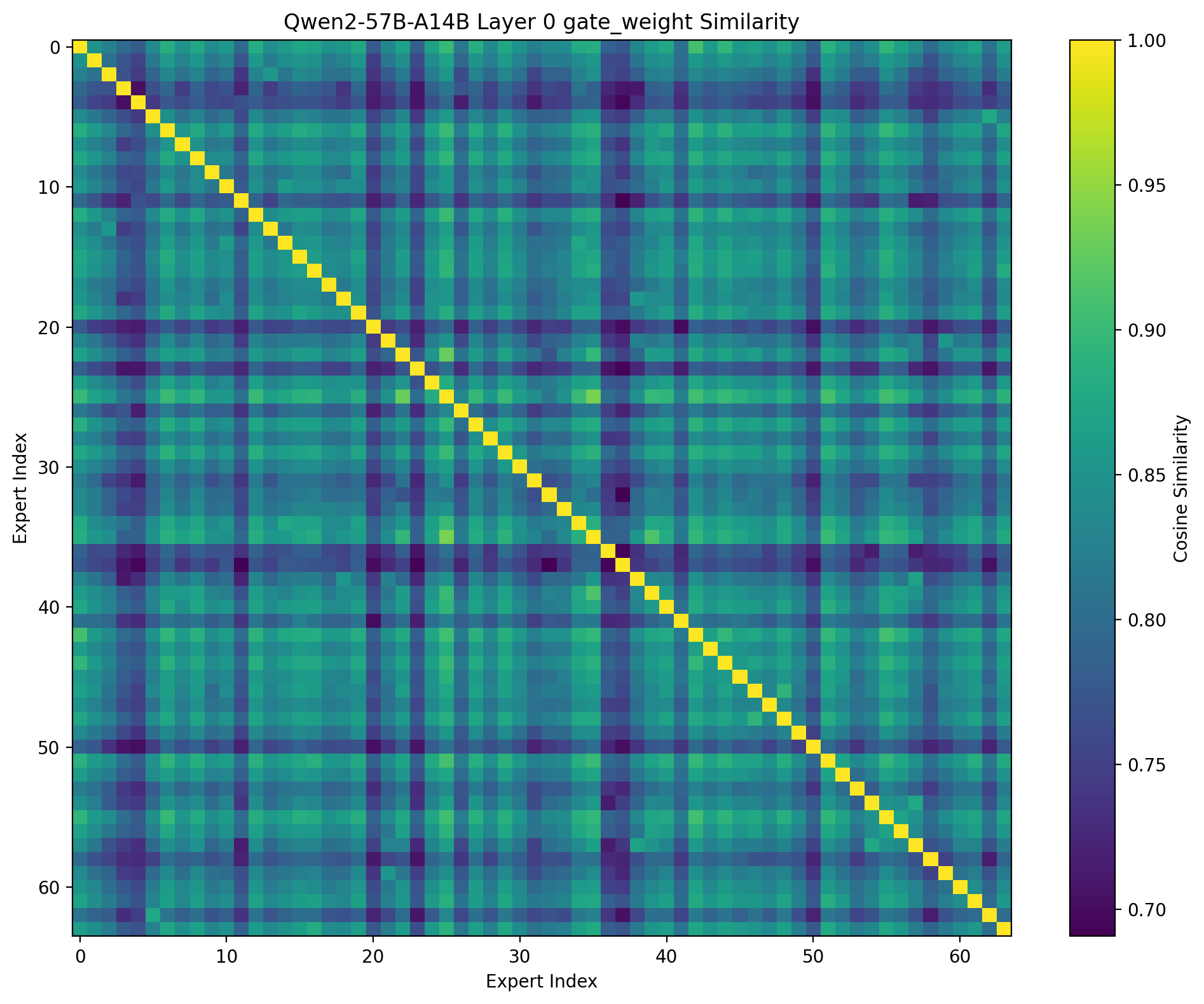}
        \subcaption{Qwen2, Layer 0}
    \end{minipage}
    \hfill
    \begin{minipage}[b]{0.24\textwidth}
        \centering
        \includegraphics[width=\textwidth]{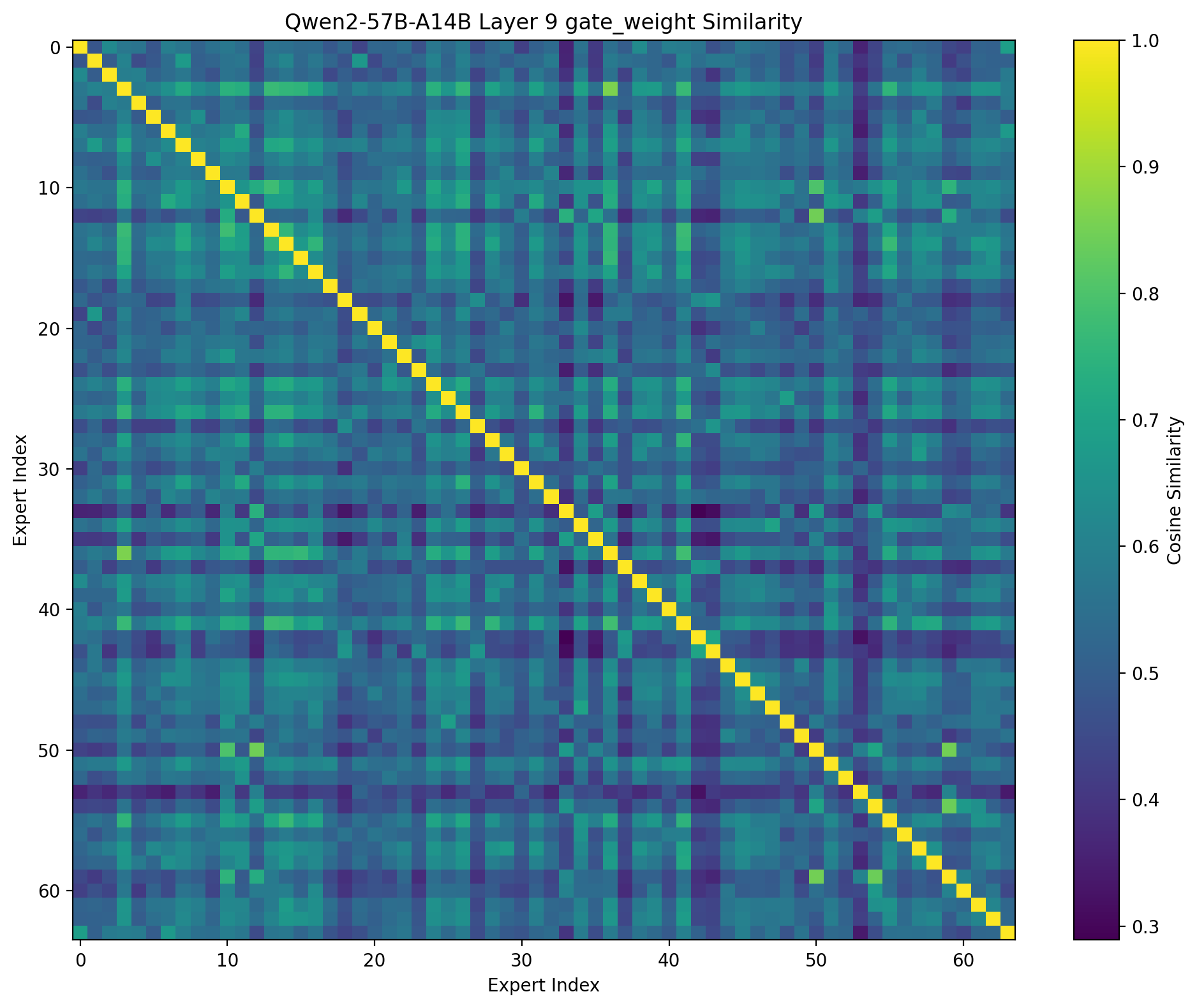}
        \subcaption{Qwen2, Layer 9}
    \end{minipage}
    \hfill
    \begin{minipage}[b]{0.24\textwidth}
        \centering
        \includegraphics[width=\textwidth]{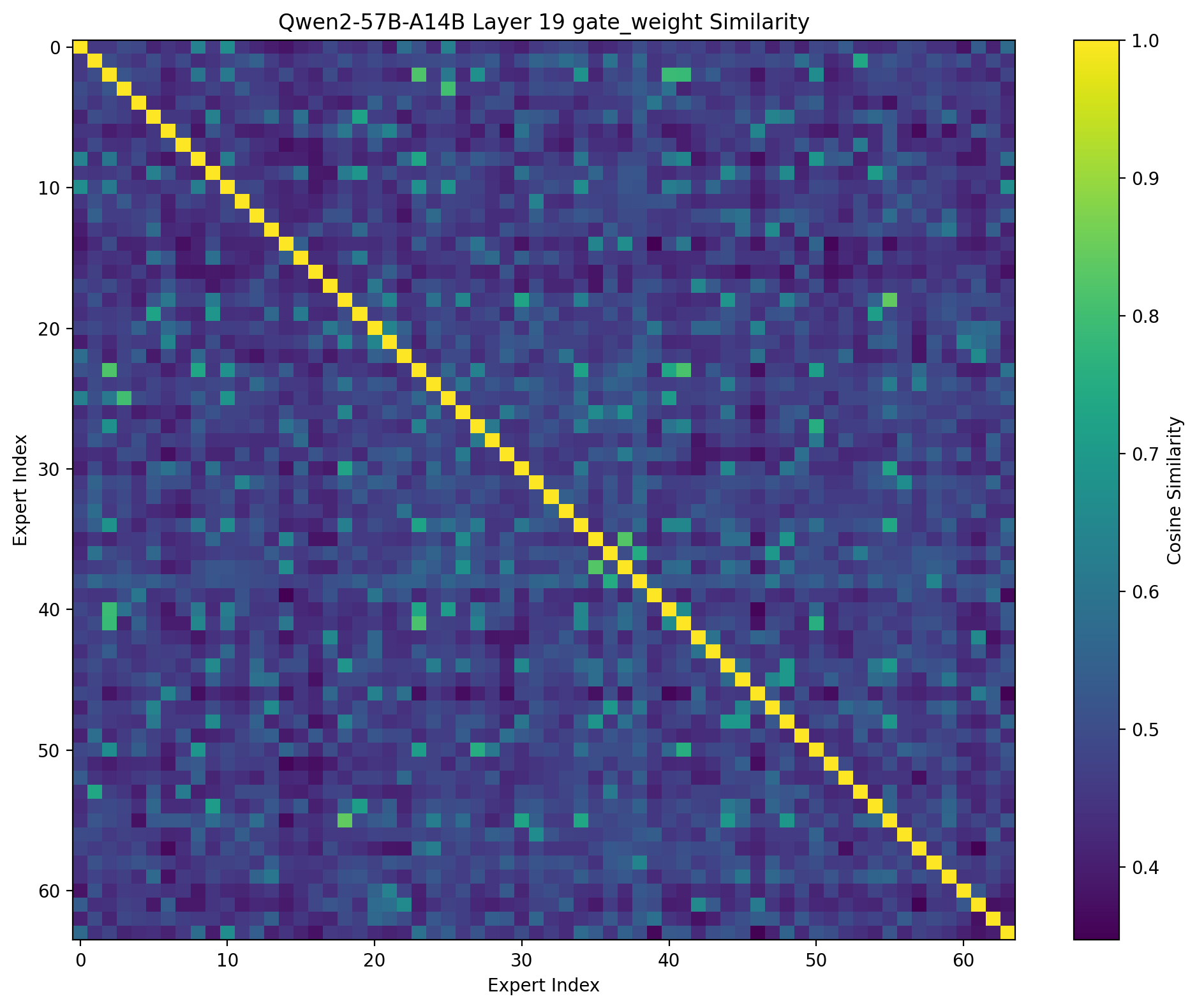}
        \subcaption{Qwen2, Layer 19}
    \end{minipage}
    \hfill
    \begin{minipage}[b]{0.24\textwidth}
        \centering
        \includegraphics[width=\textwidth]{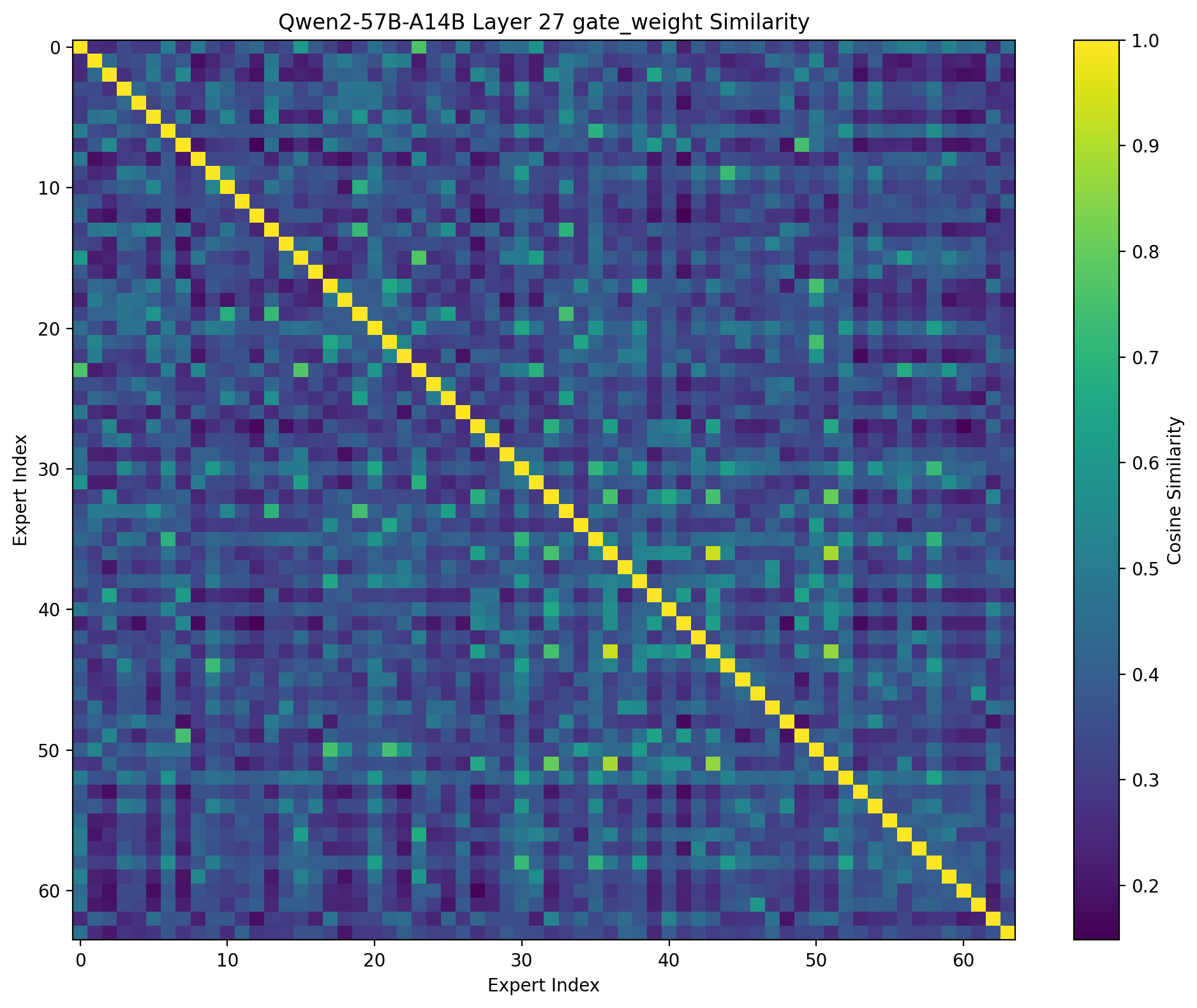}
        \subcaption{Qwen2, Layer 27}
    \end{minipage}
    \caption{Pairwise cosine similarity between Router weights on Qwen2-57B-A14B}
    \label{fig:router_similarity}
\end{figure*}

\subsection{Appendix B: Deployment Efficiency}

\begin{figure*}[!th]
    \centering
    \includegraphics[width=.8\linewidth]{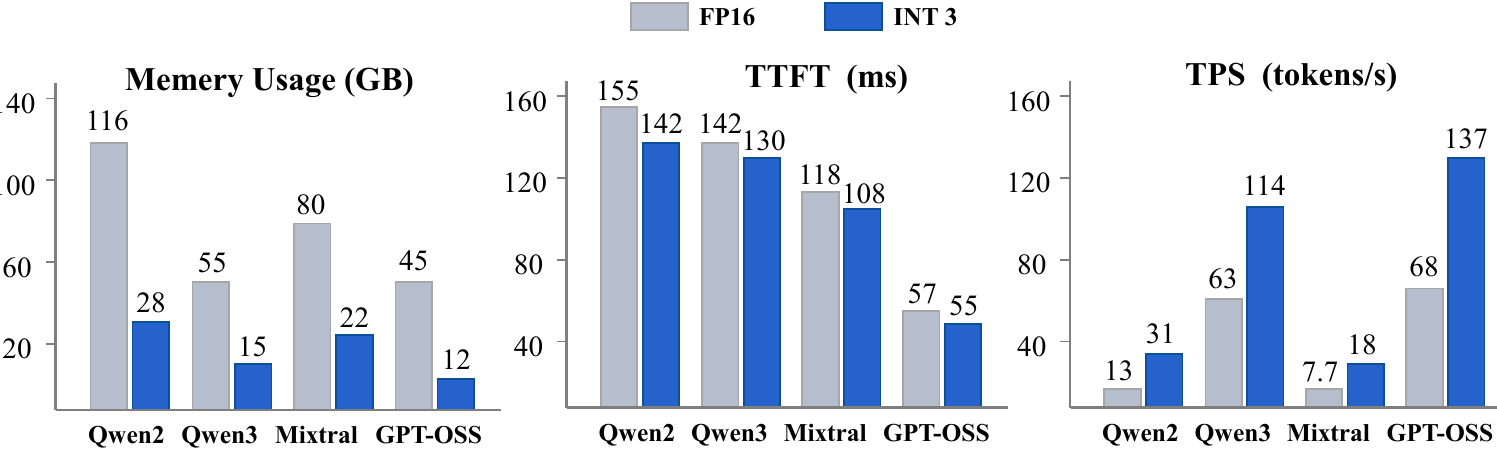}
    \caption{Figure 6: Memory footprint, TTFT, and decode throughput of four MoE models under FP16 vs INT3 quantization. INT3 reduces memory by 3.5–4× and improves throughput by 1.8–2.4×.}
    \label{fig:efficiency}
\end{figure*}

All measurements are conducted on gemlite package with batch size 1 and a 128-token prompt. Figure~\ref{fig:efficiency} reports the memory footprint, time-to-first-token (TTFT), and decode throughput (TPS) for the four MoE models under both FP16 and INT3 precision. Three consistent patterns emerge across all models.

\label{sec:efficiency}

\textbf{Memory footprint shrinks by 3.5--4$\times$.} INT3 quantization reduces the memory required to host each model substantially: Qwen2-57B-A14B drops from $116$ GB to $28.9$ GB ($4.0\times$), Mixtral-8$\times$7B from $80$ GB to $22.8$ GB ($3.5\times$), and Qwen3-30B-A3B from $55.94$ GB to $15.6$ GB ($3.6\times$). This makes single-GPU deployment of $50$B+ MoE models feasible on a commodity 40 GB or 80 GB accelerator.

\textbf{Decode throughput scales near-linearly with the compression ratio.} Since decode is memory-bandwidth-bound, the reduction in weight footprint directly translates to higher TPS: Qwen2 accelerates from $13.35$ to $31.6$ tokens/s ($2.4\times$), Qwen3 from $63.05$ to $114.9$ ($1.8\times$), Mixtral from $7.72$ to $18.5$ ($2.4\times$), and GPT-OSS-20B from $68.31$ to $137.2$ ($2.0\times$). The consistent $2\times$+ speedup across architectures of different expert-pool sizes confirms that the gains stem from weight-bandwidth reduction rather than any model-specific optimization.

\textbf{TTFT improves modestly.} Since prefill is compute-bound rather than bandwidth-bound, the TTFT speedup is smaller (typically $1.05$--$1.10\times$), as expected. The bottleneck shifts from weight loading to dequantization and matrix multiplication, which W3 cannot fundamentally accelerate without lower-level hardware support.

Together, these results show that FEED's accuracy gains are realized in practice: the resulting INT3 models can be deployed on smaller hardware footprints and serve significantly higher request throughput, without sacrificing the quality improvements documented in Section 4.

\subsection{Appendix C}

\begin{table*}[ht]
\centering
\small
\setlength{\tabcolsep}{4.2pt}
\resizebox{\textwidth}{!}{%
\begin{tabular}{llccccccccccc}
\toprule
Model & Method & Wiki2 ($\downarrow$) & C4 ($\downarrow$) & Avg. ($\uparrow$) & PIQA & HellaS & ARC-e & ARC-c & WinoG & OBQA & BoolQ & Lambada \\
\midrule
\multirow{7}{*}{Qwen3-30B-A3B} & FP & 8.70 & 12.31 & 70.21 & 80.25 & 77.70 & 79.00 & 56.31 & 70.32 & 45.20 & 88.65 & 64.28 \\
 & RTN & $7.01\times 10^{4}$ & $1.14\times 10^{5}$ & 30.61 & 52.88 & 27.35 & 25.97 & 25.34 & 48.30 & 25.80 & 39.17 & 0.00 \\
 & LLM-QAT & 21.96 & 27.17 & 53.04 & 69.35 & 56.24 & 60.01 & \textbf{40.96} & 54.54 & 34.20 & 76.77 & 32.24 \\
 & MoEQuant & 20.24 & 25.37 & 49.12 & 68.61 & 53.82 & 55.22 & 34.04 & 52.88 & 31.60 & 64.86 & 31.89 \\
 & \textbf{MoEQuant + FEED} & 20.21 & \textbf{25.08} & 52.94 & \textbf{69.53} & \textbf{57.69} & 56.78 & 35.67 & 57.38 & 33.40 & \textbf{79.91} & 33.13 \\
 & GPTQ & 20.70 & 30.79 & 47.94 & 59.63 & 53.56 & 43.01 & 29.27 & 55.96 & 34.40 & 75.17 & 32.55 \\
 & \textbf{GPTQ + FEED} & \textbf{17.72} & 27.04 & \textbf{53.98} & 69.04 & 56.61 & \textbf{61.70} & 39.68 & \textbf{58.25} & \textbf{34.80} & 77.52 & \textbf{34.26} \\
\midrule
\multirow{7}{*}{Qwen2-57B-A14B} & FP & 6.08 & 8.83 & 69.70 & 80.74 & 81.20 & 70.37 & 49.91 & 74.27 & 44.20 & 85.60 & 71.28 \\
 & RTN & 34.36 & 42.11 & 45.93 & 70.62 & 56.87 & 55.81 & 36.18 & 56.35 & 33.80 & 44.46 & 13.32 \\
 & LLM-QAT & 9.66 & 13.82 & 63.86 & 78.51 & 70.69 & \textbf{71.25} & \textbf{47.18} & 70.24 & \textbf{41.60} & 81.25 & 50.19 \\
 & MoEQuant & 15.69 & 22.24 & 51.98 & 71.82 & 59.84 & 59.18 & 36.52 & 60.62 & 35.60 & 64.68 & 27.61 \\
 & \textbf{MoEQuant + FEED} & 10.24 & 14.82 & 61.84 & 77.04 & 69.21 & 65.36 & 43.69 & 71.35 & 39.60 & 80.28 & 48.22 \\
 & GPTQ & \textbf{7.55} & 13.06 & 65.05 & \textbf{78.78} & 72.22 & 68.90 & 46.50 & 70.72 & 41.00 & 81.87 & 60.41 \\
 & \textbf{GPTQ + FEED} & 7.58 & \textbf{12.29} & \textbf{66.01} & 78.45 & \textbf{72.55} & 67.21 & 44.03 & \textbf{71.90} & \textbf{41.60} & \textbf{84.65} & \textbf{67.68} \\
\midrule
\multirow{7}{*}{Mixtral-8$\times$7B} & FP & 3.84 & 6.97 & 74.77 & 83.08 & 84.26 & 82.70 & 59.73 & 77.11 & 49.60 & 85.96 & 75.71 \\
 & RTN & $4.49\times 10^{4}$ & $4.49\times 10^{4}$ & 30.78 & 49.78 & 25.91 & 26.35 & 27.65 & 48.22 & 26.40 & 41.90 & 0.00 \\
 & LLM-QAT & 7.63 & 10.89 & 61.02 & 77.20 & 70.18 & 71.13 & 44.80 & 60.06 & 37.00 & 74.68 & 53.12 \\
 & MoEQuant & 8.30 & 11.81 & 58.91 & 74.59 & 67.26 & 70.29 & 44.54 & 57.14 & 34.40 & 75.29 & 47.78 \\
 & \textbf{MoEQuant + FEED} & 10.08 & 13.35 & 68.07 & 78.73 & 72.27 & \textbf{76.85} & 49.83 & 72.45 & 43.80 & \textbf{83.39} & 67.22 \\
 & GPTQ & 6.28 & 10.69 & 62.60 & 77.26 & 71.91 & 70.20 & 44.88 & 64.64 & 40.80 & 76.06 & 55.03 \\
 & \textbf{GPTQ + FEED} & \textbf{4.95} & \textbf{8.63} & \textbf{68.93} & \textbf{79.87} & \textbf{73.17} & 75.67 & \textbf{51.28} & \textbf{74.03} & \textbf{44.60} & 82.60 & \textbf{70.24} \\
\midrule
\multirow{7}{*}{GPT-OSS-20B} & FP & -- & -- & 57.08 & 77.37 & 57.87 & 75.67 & 48.55 & 66.46 & 40.20 & 75.57 & 14.96 \\
 & RTN & -- & -- & 44.81 & 70.29 & 48.32 & 62.63 & 35.07 & 56.75 & 32.60 & 49.63 & 3.15 \\
 & LLM-QAT & -- & -- & 52.80 & 73.56 & \textbf{55.15} & \textbf{72.69} & \textbf{44.20} & 61.64 & 36.80 & 69.27 & 9.09 \\
 & MoEQuant & -- & -- & 51.88 & 73.88 & 51.17 & 71.46 & 43.69 & 62.04 & 36.40 & 68.47 & 7.91 \\
 & \textbf{MoEQuant + FEED} & -- & -- & 52.81 & 73.83 & 52.68 & 72.43 & 43.69 & \textbf{62.75} & \textbf{37.80} & 70.83 & 8.50 \\
 & GPTQ & -- & -- & 52.51 & 73.39 & 54.30 & 69.36 & 42.83 & 62.04 & 36.80 & 68.72 & \textbf{12.64} \\
 & \textbf{GPTQ + FEED} & -- & -- & \textbf{53.17} & \textbf{74.59} & 54.75 & 70.24 & 42.92 & 62.04 & 37.00 & \textbf{71.47} & 12.34 \\
\bottomrule
\end{tabular}%
}
\caption{Detailed 3-bit weight-only quantization results across four MoE models on perplexity (WikiText-2, C4) and all eight zero-shot reasoning benchmarks. Best quantized results are highlighted in \textbf{bold}.}
\label{tab:appendix_w3}
\end{table*}
\begin{table*}[ht]
\centering
\small
\setlength{\tabcolsep}{4.2pt}
\resizebox{\textwidth}{!}{%
\begin{tabular}{llccccccccccc}
\toprule
Model & Method & Wiki2 ($\downarrow$) & C4 ($\downarrow$) & Avg. ($\uparrow$) & PIQA & HellaS & ARC-e & ARC-c & WinoG & OBQA & BoolQ & Lambada \\
\midrule
\multirow{7}{*}{Qwen3-30B-A3B} & FP & 8.70 & 12.31 & 70.21 & 80.25 & 77.70 & 79.00 & 56.31 & 70.32 & 45.20 & 88.65 & 64.28 \\
 & RTN & 10.44 & 14.22 & 64.47 & 77.48 & 73.54 & 70.29 & 44.54 & 67.17 & 40.80 & 85.81 & 56.10 \\
 & LLM-QAT & 10.07 & 13.87 & 66.04 & 77.42 & 74.29 & 73.48 & 50.26 & 64.80 & 41.60 & 87.58 & 58.91 \\
 & MoEQuant & 10.05 & 13.68 & 66.57 & 77.75 & 74.55 & 73.53 & 49.23 & 67.72 & 42.60 & 87.86 & 59.29 \\
 & \textbf{MoEQuant + FEED} & 9.99 & 13.60 & 66.83 & 77.64 & 74.81 & 72.94 & 49.91 & 68.75 & 43.20 & 87.34 & 60.02 \\
 & GPTQ & \textbf{9.27} & 13.17 & 67.59 & \textbf{78.56} & \textbf{75.45} & 74.92 & 51.28 & 68.27 & 43.00 & \textbf{88.01} & \textbf{61.20} \\
 & \textbf{GPTQ + FEED} & \textbf{9.27} & \textbf{13.13} & \textbf{68.01} & 77.80 & 75.29 & \textbf{77.10} & \textbf{53.41} & \textbf{69.06} & \textbf{43.60} & 87.61 & 60.18 \\
\midrule
\multirow{7}{*}{Qwen2-57B-A14B} & FP & 6.08 & 8.83 & 69.70 & 80.74 & 81.20 & 70.37 & 49.91 & 74.27 & 44.20 & 85.60 & 71.28 \\
 & RTN & 7.94 & 11.37 & 65.79 & 78.51 & 74.21 & 70.37 & 47.10 & 71.19 & 41.80 & 82.51 & 60.62 \\
 & LLM-QAT & 6.82 & 9.99 & 68.08 & 80.52 & 78.32 & 70.20 & 48.21 & 72.93 & 42.80 & 85.29 & 66.37 \\
 & MoEQuant & 7.85 & 11.28 & 66.35 & 79.54 & 74.23 & 71.09 & 47.95 & 73.09 & 41.80 & 81.56 & 61.53 \\
 & \textbf{MoEQuant + FEED} & 7.77 & 11.24 & 66.41 & 79.98 & 74.94 & 70.37 & 48.98 & 72.85 & 42.00 & 81.41 & 60.76 \\
 & GPTQ & 6.51 & 9.83 & \textbf{69.81} & 80.69 & \textbf{78.94} & \textbf{75.42} & \textbf{51.02} & 73.88 & \textbf{43.60} & \textbf{85.66} & 69.25 \\
 & \textbf{GPTQ + FEED} & \textbf{6.45} & \textbf{9.73} & 69.33 & \textbf{81.34} & 78.40 & 71.09 & 48.55 & \textbf{74.03} & 43.00 & 85.26 & \textbf{72.94} \\
\midrule
\multirow{7}{*}{Mixtral-8$\times$7B} & FP & 3.84 & 6.97 & 74.77 & 83.08 & 84.26 & 82.70 & 59.73 & 77.11 & 49.60 & 85.96 & 75.71 \\
 & RTN & 5.00 & 8.15 & 70.62 & 82.54 & 79.81 & 79.55 & 54.86 & 72.61 & 46.80 & 78.69 & 70.07 \\
 & LLM-QAT & 4.88 & 8.10 & 70.04 & 81.56 & 77.05 & 79.04 & 55.12 & 71.98 & 43.40 & 80.34 & 71.81 \\
 & MoEQuant & 5.26 & 8.66 & 68.99 & 81.50 & 76.86 & 77.19 & 54.27 & 68.19 & 44.60 & 79.39 & 69.90 \\
 & \textbf{MoEQuant + FEED} & 5.30 & 8.75 & 69.07 & 81.94 & 76.34 & 77.19 & 54.61 & 70.24 & 42.80 & 79.60 & 69.87 \\
 & GPTQ & 4.63 & 7.86 & 70.84 & 81.39 & 77.24 & 80.18 & 55.80 & 72.45 & 45.20 & 83.76 & 70.72 \\
 & \textbf{GPTQ + FEED} & \textbf{4.17} & \textbf{7.31} & \textbf{73.50} & \textbf{82.86} & \textbf{81.47} & \textbf{81.19} & \textbf{57.34} & \textbf{76.09} & \textbf{47.40} & \textbf{85.69} & \textbf{75.94} \\
\midrule
\multirow{7}{*}{GPT-OSS-20B} & FP & -- & -- & 57.08 & 77.37 & 57.87 & 75.67 & 48.55 & 66.46 & 40.20 & 75.57 & 14.96 \\
 & RTN & -- & -- & 52.97 & 75.14 & 55.03 & 72.05 & 46.59 & 61.33 & 36.60 & 69.51 & 7.50 \\
 & LLM-QAT & -- & -- & \textbf{55.85} & 76.17 & 57.80 & \textbf{75.08} & \textbf{47.61} & 66.54 & 38.80 & 74.34 & 10.46 \\
 & MoEQuant & -- & -- & 55.05 & 76.82 & 57.05 & 73.99 & 46.42 & 65.27 & 38.80 & 70.61 & 11.47 \\
 & \textbf{MoEQuant + FEED} & -- & -- & 54.85 & \textbf{76.88} & 57.10 & 73.48 & 47.18 & 65.35 & \textbf{39.40} & 70.67 & 8.77 \\
 & GPTQ & -- & -- & 55.41 & 76.22 & 57.35 & 72.94 & 45.99 & \textbf{66.93} & 38.80 & 72.69 & 12.36 \\
 & \textbf{GPTQ + FEED} & -- & -- & 55.73 & 76.06 & \textbf{57.81} & 73.65 & 47.44 & 64.33 & 38.60 & \textbf{74.98} & \textbf{13.00} \\
\bottomrule
\end{tabular}%
}
\caption{Detailed 4-bit weight-only quantization results across four MoE models on perplexity (WikiText-2, C4) and all eight zero-shot reasoning benchmarks. Best quantized results are highlighted in \textbf{bold}.}
\label{tab:appendix_w4}
\end{table*}

\end{document}